\documentclass[10pt,twocolumn,letterpaper]{article}

\usepackage{wacv}              

\definecolor{wacvblue}{rgb}{0.21,0.49,0.74}
\usepackage[pagebackref,breaklinks,colorlinks,allcolors=wacvblue]{hyperref}

\def\wacvPaperID{1365} 
\def\confName{WACV}
\def\confYear{2026}

\title{UniTabBank: A Large Scale Multi-Lingual, Multi-Layout, Multi-Type, Multi-Format Dataset for Table Detection}

\author{Ajoy Mondal \qquad Saumya Mundra \qquad Avijit Dasgupta \qquad C. V. Jawahar\\
CVIT, IIIT, Hyderabad, India\\
{\tt\small \{ajoy.mondal, jawahar\}@iiit.ac.in, \{saumya.mundra, avijit.dasgupta\}@research.iiit.ac.in}  }

\begin{document}
\maketitle

\begin{abstract}

Tables play a key role in conveying structured data across documents. Accurate table detection is crucial for downstream tasks like structure recognition and information extraction. However, current datasets lack diversity in format, language, and layout, limiting real-world generalization. This underscores the need for well-annotated datasets that are \textbf{multi-lingual}, \textbf{layout-diverse}, \textbf{document-agnostic}, and \textbf{format-rich}.

To address these limitations, we introduce \textbf{UniTabBank}, a large scale, diverse table detection dataset designed to reflect realistic use cases. \textbf{UniTabBank} is characterized by five key attributes: (i) \textbf{Multi-Lingual} --- supporting 28 languages (including Arabic, English, Hindi, etc.); (ii) \textbf{Multi-Layout} --- encompassing both single-column and multi-column documents; (iii) \textbf{Multi-Type} --- covering a wide range of document genres such as annual reports, books, newspapers, and magazines; (iv) \textbf{Multi-Format} --- comprising scanned documents, photographed pages, and PDFs; and finally (v) \textbf{Scale and Annotation Quality} --- consists of 55,443 document page images with 82,114 accurately annotated table instances, offering scale and annotation precision. 

Additionally, we introduce \textbf{UniTabDet}, a YOLO-based model for table detection, which outperforms state-of-the-arts on eight out of nine table detection benchmarks. Cross-benchmark evaluation highlights the strong generalization capability of \textbf{UniTabBank} compared to existing benchmarks. The dataset and models are available \href{https://ajoymondal.github.io/UniTabBank/}{\textit{here}}. 

\end{abstract}

\begin{figure}[!ht]
\centerline{
\fbox{\includegraphics[width=0.14\textwidth, height=0.14\textwidth]{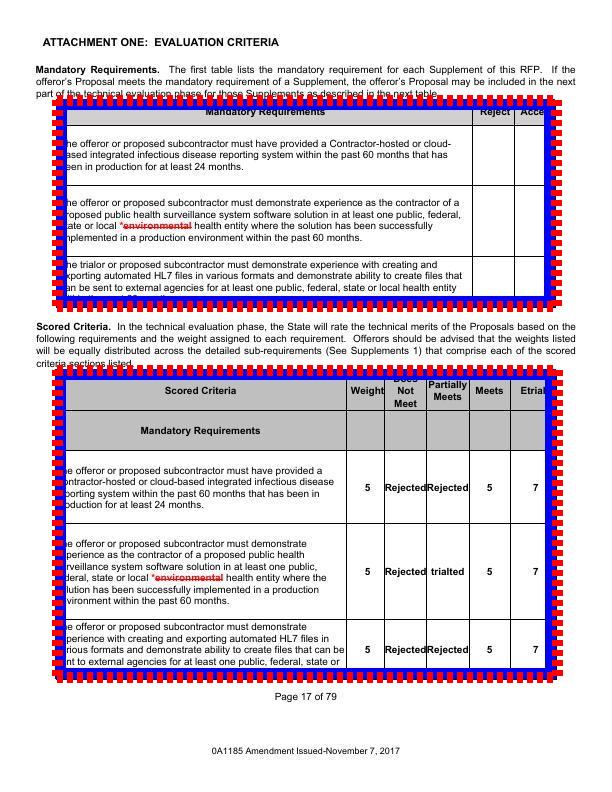}}
\hspace{0.001\textwidth}
\fbox{\includegraphics[width=0.14\textwidth, height=0.14\textwidth]{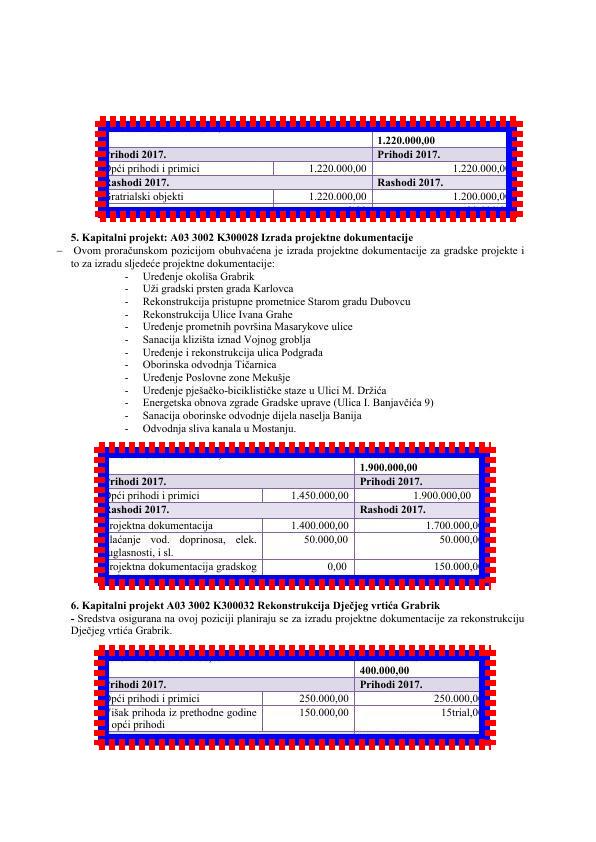}}
\hspace{0.001\textwidth}
\fbox{\includegraphics[width=0.14\textwidth, height=0.14\textwidth]{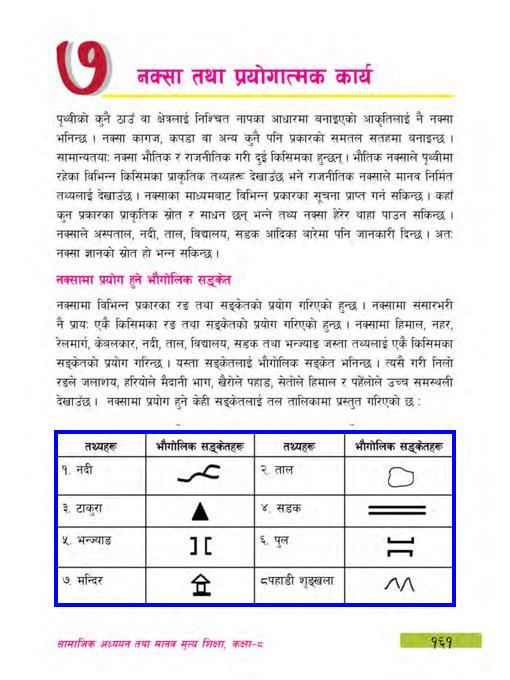}}}
\vspace{0.003\textwidth}
\centerline{
\fbox{\includegraphics[width=0.14\textwidth, height=0.14\textwidth]{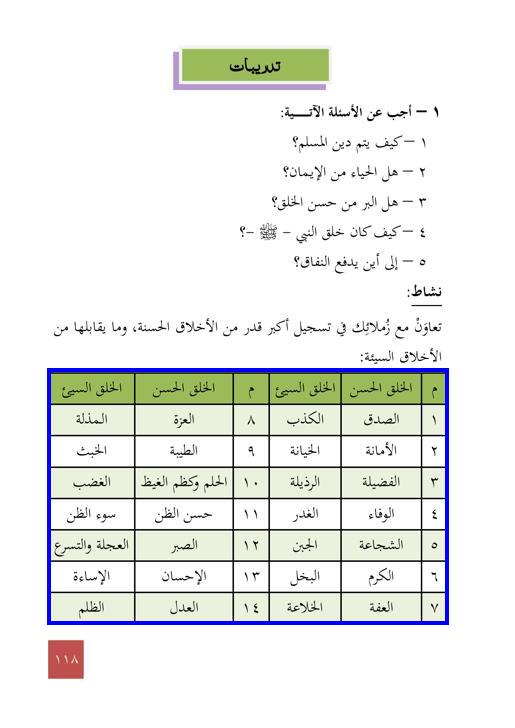}}
\hspace{0.001\textwidth}
\fbox{\includegraphics[width=0.14\textwidth, height=0.14\textwidth]{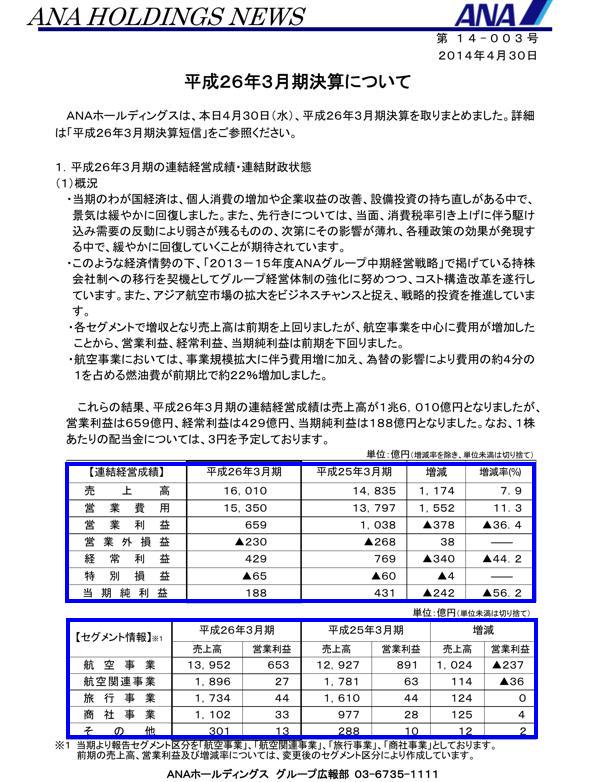}}
\hspace{0.001\textwidth}
\fbox{\includegraphics[width=0.14\textwidth, height=0.14\textwidth]{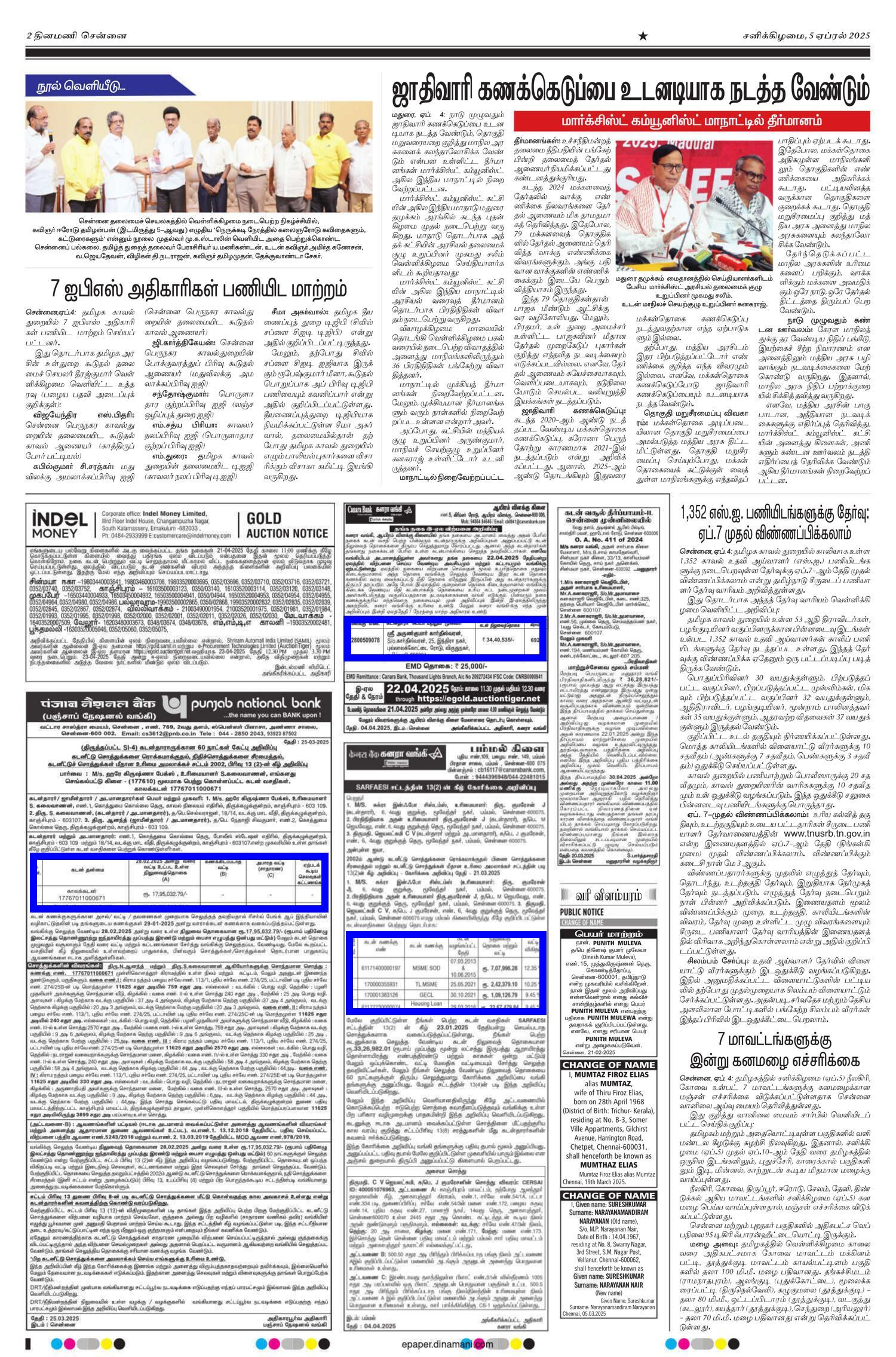}}}
\vspace{0.003\textwidth}
\centerline{
\fbox{\includegraphics[width=0.14\textwidth, height=0.14\textwidth]{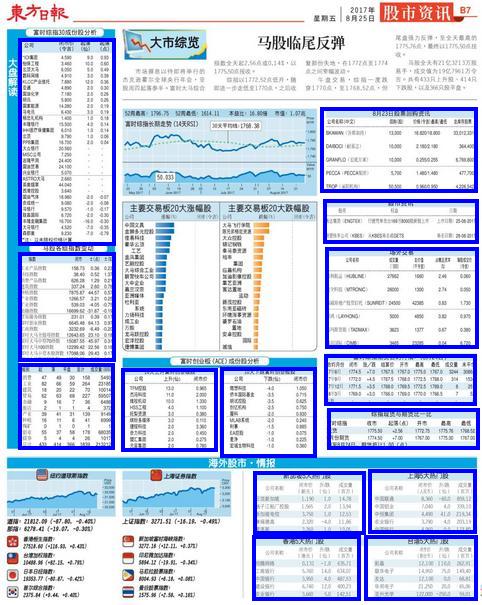}}
\hspace{0.001\textwidth}
\fbox{\includegraphics[width=0.14\textwidth, height=0.14\textwidth]{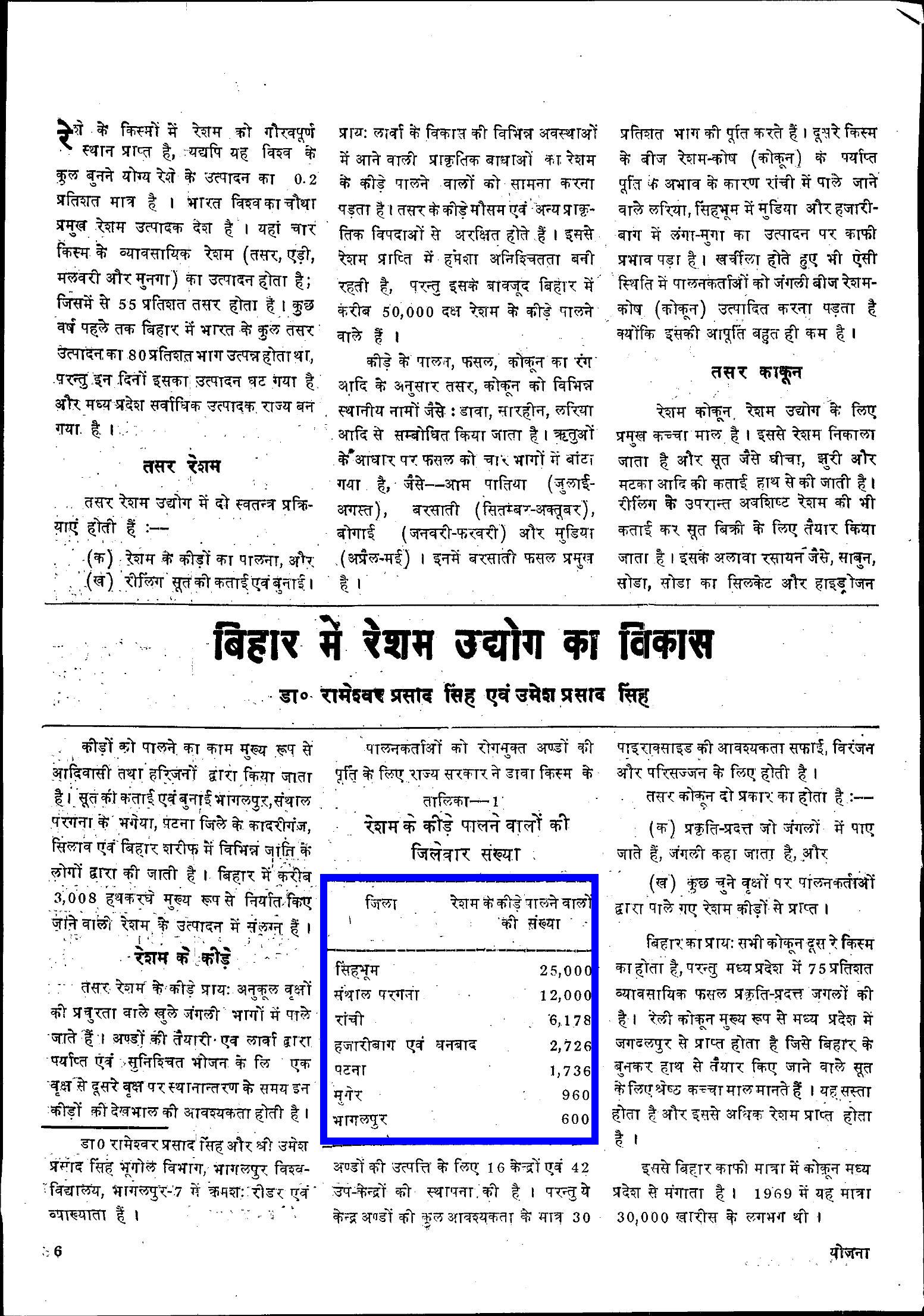}}
\hspace{0.001\textwidth}
\fbox{\includegraphics[width=0.14\textwidth, height=0.14\textwidth]{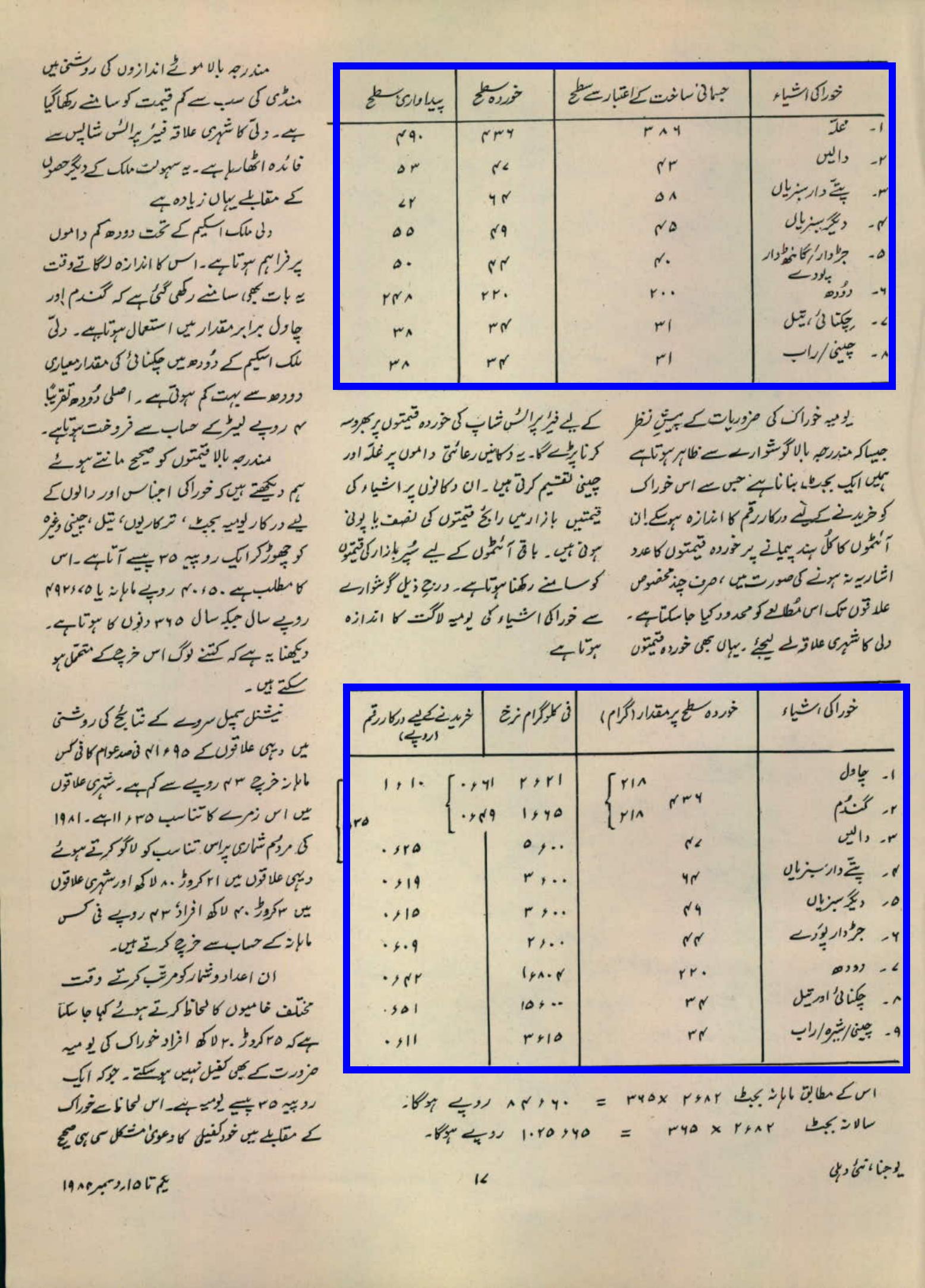}}}
\caption{Examples of complex document pages with annotated table bounding boxes with blue colored rectangles across different document formats, types, layouts, and languages.}\label{fig:enter-label} 
\end{figure}

\section{Introduction} \label{sec:intro}
\setlength{\fboxrule}{0.1pt}
\begin{figure}[!ht]
\centerline{
\fcolorbox{green}{green}{\includegraphics[width=0.14\textwidth,height=0.14\textwidth]{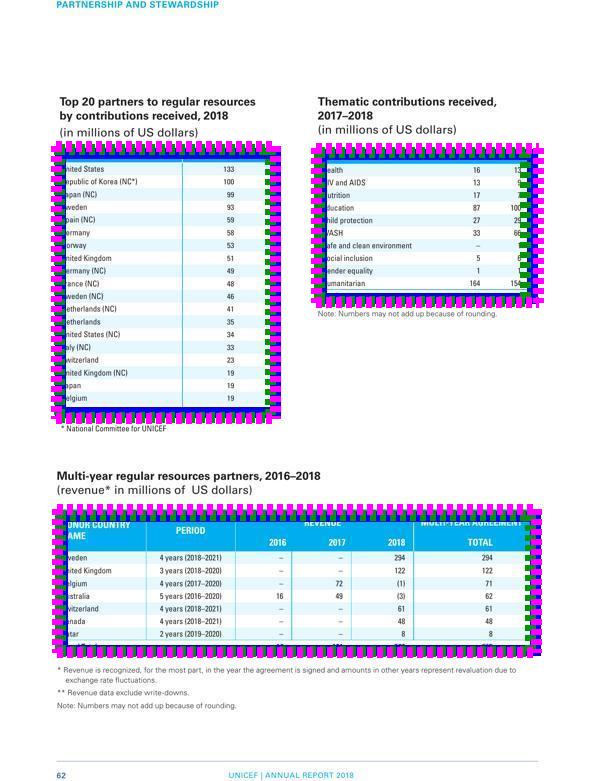}} 
\hspace{-0.003\textwidth}
\fcolorbox{green}{green}{\includegraphics[width=0.14\textwidth,height=0.14\textwidth]{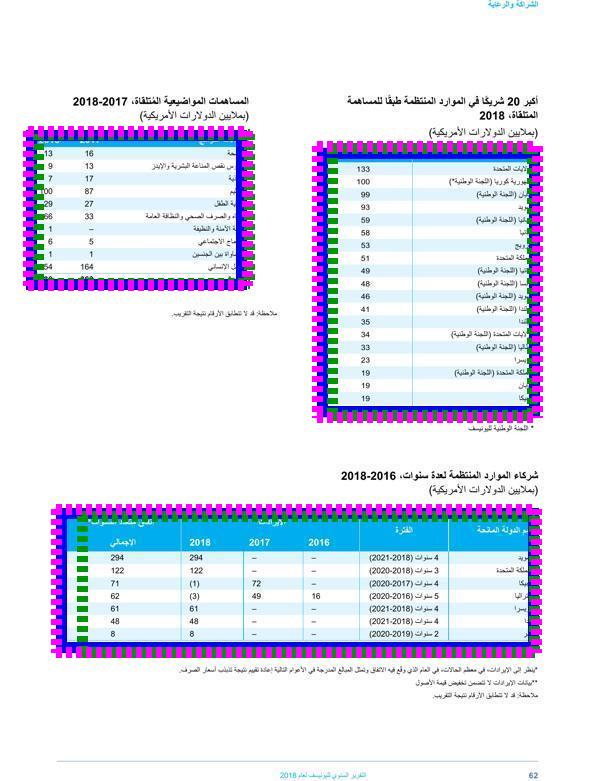}}
\hspace{-0.003\textwidth}
\fcolorbox{green}{green}{\includegraphics[width=0.14\textwidth,height=0.14\textwidth]{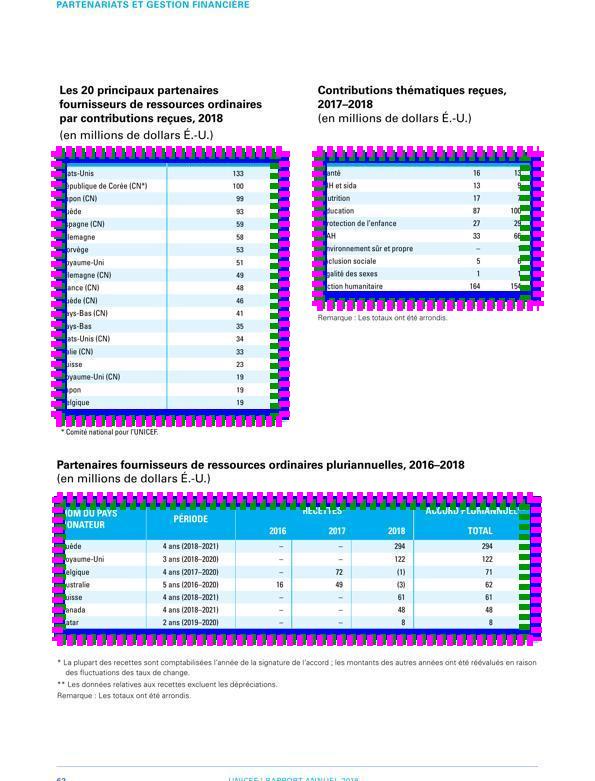}}}
\vspace{0.003\textwidth}
\centerline{
\fcolorbox{green}{green}{\includegraphics[width=0.14\textwidth,height=0.14\textwidth]{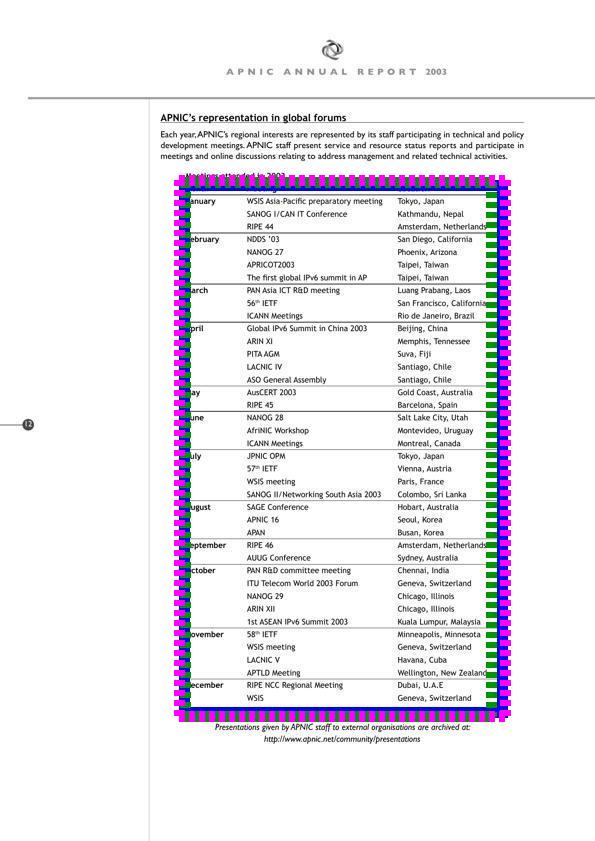}} 
\hspace{-0.003\textwidth}
\fcolorbox{red}{red}{\includegraphics[width=0.14\textwidth,height=0.14\textwidth]{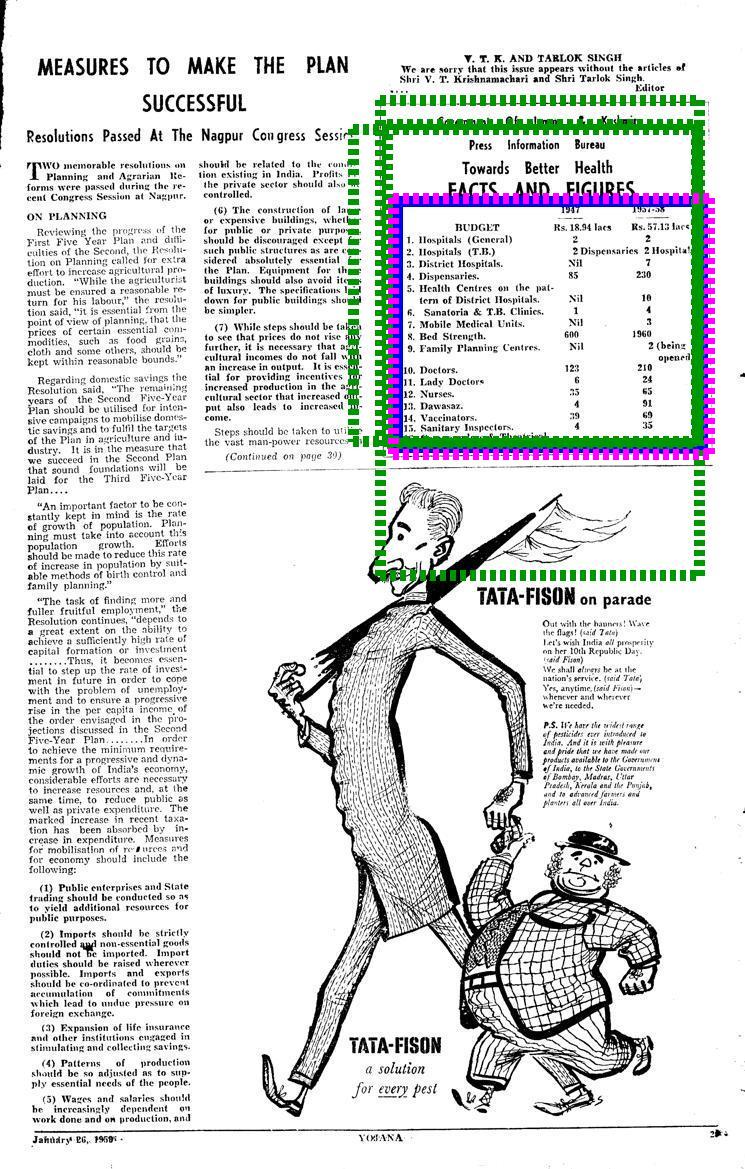}}
\hspace{-0.003\textwidth}
\fcolorbox{red}{red}{\includegraphics[width=0.14\textwidth,height=0.14\textwidth]{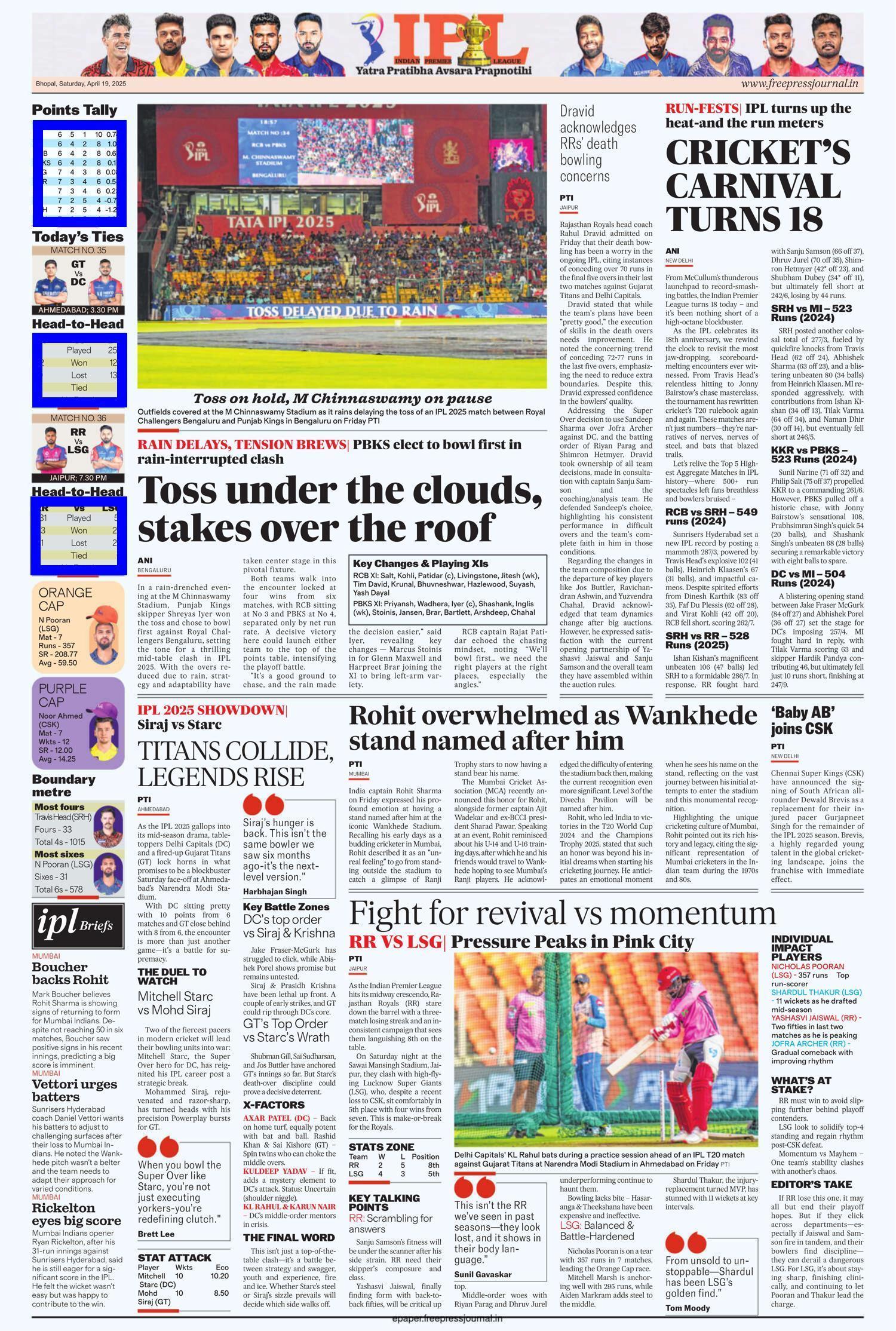}}}
\vspace{0.003\textwidth}
\centerline{
\fcolorbox{red}{red}{\includegraphics[width=0.14\textwidth,height=0.14\textwidth]{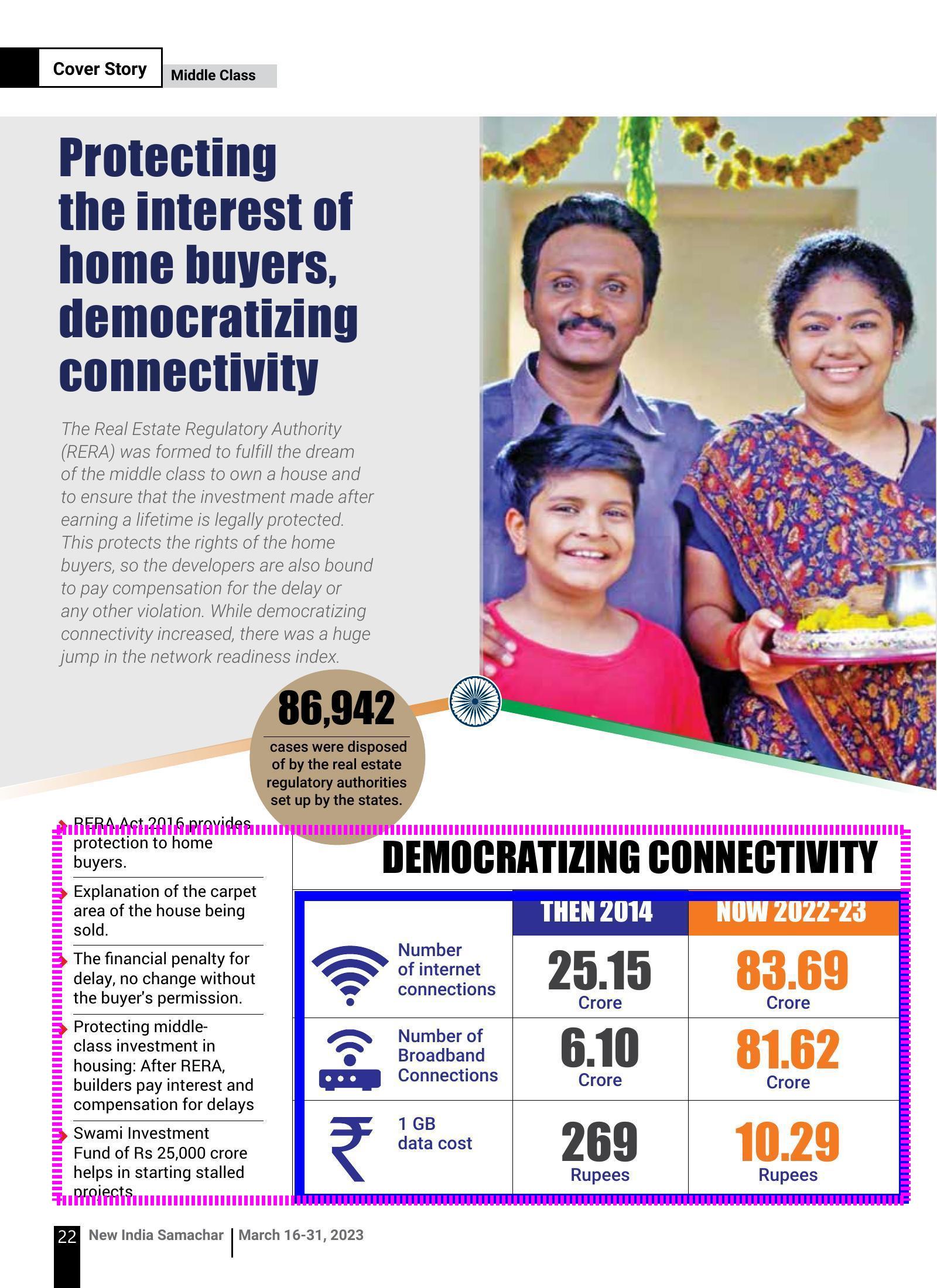}}
\hspace{-0.003\textwidth}
\fcolorbox{green}{green}{\includegraphics[width=0.14\textwidth,height=0.14\textwidth]{UNICEF_AR_2018_english_64.jpg}} 
\hspace{-0.003\textwidth}
\fcolorbox{red}{red}{\includegraphics[width=0.14\textwidth,height=0.14\textwidth]{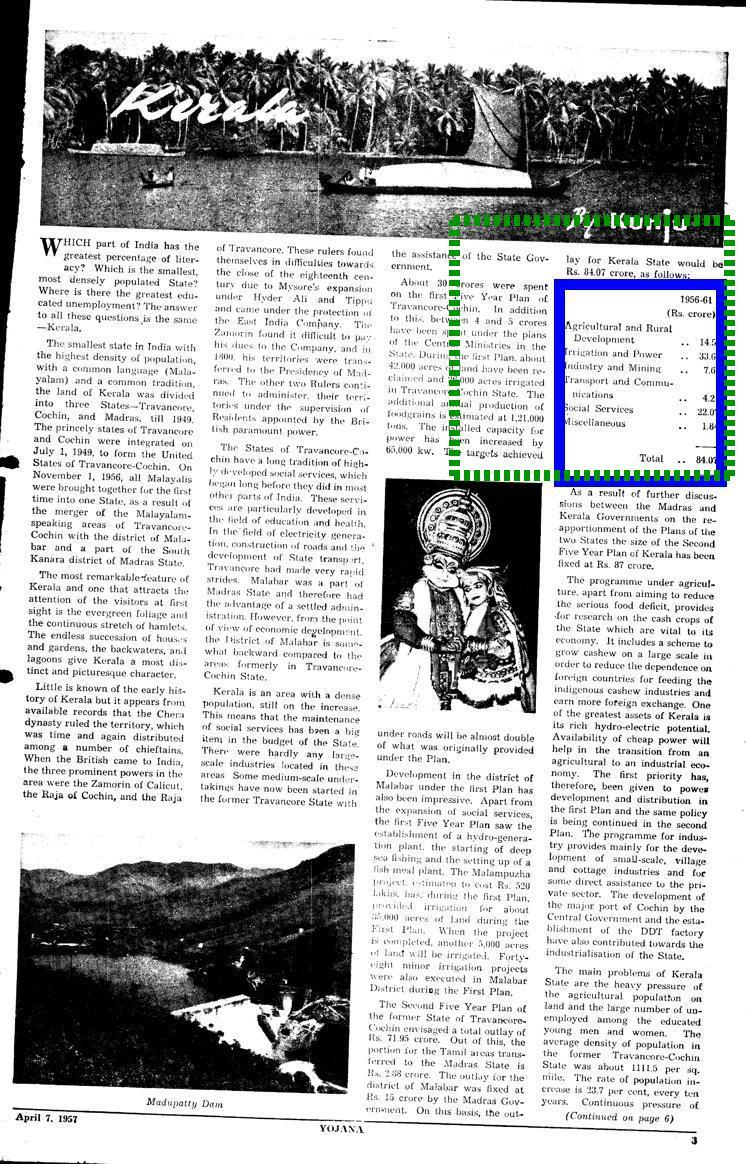}}}
\caption{Illustrates the performance of two state-of-the-art models --- Table-Transformer (TATR)~\cite{publaynet_dataset} and SparseTableDet~\cite{xiao2023table} --- across varying conditions. The images with \textbf{red} boundaries indicate \textbf{failure} cases. The images with \textbf{green} boundaries indicate \textbf{success} cases. \textbf{The first row shows documents with the same layout but in different languages (English, Arabic, and French)}. \textbf{The second row presents documents in English across multiple types: Annual Report, Magazine, and Newspaper}. \textbf{The third row displays English documents containing tables with diverse layouts: (i) bordered with separator lines, (ii) without borders but with separator lines, and (iii) without both borders and separator lines}. In the visualizations, pink and green dotted boxes represent the table detections by SparseTableDet and Table-Transformer, respectively, while blue boxes indicate the ground truth. Both models perform well when layout remains consistent across languages. However, they struggle to accurately detect tables in documents of varied types and especially under complex or minimal table layouts, highlighting the limitations of current approaches in real-world scenarios.}\label{fig:failure}
\end{figure}

Tables are an essential component of structured documents such as reports, invoices, scientific articles, and government forms, where they convey dense, relational information in a compact layout~\cite{kasem2024deep}. Detecting tables accurately is critical for downstream tasks like table structure recognition~\cite{raja2022visual,raja2025treading,tschirschwitz2025cisol}, information extraction~\cite{jirachanchaisiri2025trh2tqa}, and document understanding~\cite{kasem2024deep,agarwal2021cdec,xiao2023table}. Recent deep learning-based methods~\cite{gilani2017table,sun2019faster, agarwal2021cdec,prasad2020cascadetabnet,huang2019yolo} have achieved high accuracy in table detection tasks, using object detection frameworks such as Faster R-CNN~\cite{ren2015faster}, Cascade Mask R-CNN~\cite{cai2018cascade}, and YOLO~\cite{redmon2018yolov3}, respectively. More recently, Transformer-based models like DETR~\cite{carion2020end}, ViT~\cite{dosovitskiy2020image}, and Deformable-DETR~\cite{zhu2020deformable} have also been explored for table detection~\cite{pubtables_dataset,wang2025transtab,tncr_dataset}. However, these models are often trained and evaluated on monolingual (mostly English), limited layouts, single domain-source datasets (e.g., \textit{ICDAR-2013}~\cite{icdar2013_dataset}, \textit{TableBank}~\cite{tablebank_dataset}, and \textit{PubTables-1M}~\cite{pubtables_dataset}), which may not adequately represent the challenges posed by multi-lingual, multi-layout, multi-type, multi-format documents. These challenges include differences in script, font rendering, complex document and table layouts, etc. Due to the limitations of these datasets, the state-of-the-art fails to detect tables accurately in such cases. Fig.~\ref{fig:failure} illustrates table detection outputs using Table-Transformer~\cite{pubtables_dataset} (trained exclusively on the large-scale \textit{PubTables-1M}~\cite{pubtables_dataset}) and SparseTableDet~\cite{xiao2023table} (trained on the domain-specific \textit{ICT-TD}~\cite{xiao2025revisiting}). Both models often fail to detect tables accurately across diverse document types and complex layouts. Images with red boundaries highlight failure cases, while those with green boundaries indicate successful detections. These limitations highlight the challenges in generalizing table detection models beyond their training distributions.        

Many benchmarks exist for table detection shown in Table~\ref{tab:comparison_existing}, including \textit{ICDAR-2013}~\cite{icdar2013_dataset}, \textit{UNLV}~\cite{unlv_dataset}, \textit{DeepFigures}~\cite{deepfigures_dataset}, \textit{ICDAR-2019}~\cite{icdar2019_dataset}, \textit{Marmot}~\cite{marmot_dataset}, \textit{TNCR}~\cite{tncr_dataset}, \textit{STDW}~\cite{stdw_dataset}, \textit{ICT-TD}~\cite{xiao2025revisiting}, \textit{CamCap}~\cite{camcap_dataset}, \textit{CTE}~\cite{cte_dataset}, \textit{TableBank}~\cite{tablebank_dataset}, and \textit{PubTables-1M}~\cite{pubtables_dataset}. However, despite their contributions, most of these datasets exhibit following \textbf{limitations}.   

\begin{table*}[!ht]
\centering
\small
\addtolength{\tabcolsep}{-2.7pt}
\begin{tabular}{l| r |r |l |l |l |l} \hline
\textbf{Dataset} &\textbf{\#Image} &\textbf{\#Instance} &\textbf{A.M} &\textbf{Format} &\textbf{Document Type} &\textbf{Language} \\\hline
\textit{ICDAR-2013}~\cite{icdar2013_dataset} &238 &150 &Manual &PDF, Scanned &Government documents &English \\\hline
\textit{ICDAR-2019}~\cite{icdar2019_dataset} &1,639 &3,600 &Manual &PDF, Scanned &Books, Scientific journals, &English \\
& & & & & Forms, Financial statements & \\\hline
\textit{UNLV}~\cite{unlv_dataset} &2,889 &558 &Manual &Scanned &Technical reports, magazines, &English \\
& & & & &Business letters, Newspapers & \\\hline 
\textit{DeepFigures}~\cite{deepfigures_dataset} &5.5M &1.4M &Automatic &PDF &Research articles  &English \\\hline
\textit{Marmot}~\cite{marmot_dataset} &2000 &958 &Semi-automatic &PDF &Books and Research articles  &English, Chinese  \\\hline
\textit{TNCR}~\cite{tncr_dataset} &6,621 &9,428 &Semi automatic &PDF and Scanned &- &English \\\hline
\textit{STDW}~\cite{stdw_dataset} &7,000 &12,431 &Manual &PDF &Invoices, Research papers, &English, German, \\
& & & & &Books &Japanese, Hindi, etc. \\\hline
\textit{ICT-TD}~\cite{xiao2025revisiting} &5000 &- &Manual &PDF &ICT commodities &English \\\hline
\textit{TableBank}~\cite{tablebank_dataset} &- &417,234 &Automatic &Word and Latex &- & English, Chinese, \\
& & & &documents & &Japanese, Arabic\\\hline
\textit{PubTables-1M}~\cite{pubtables_dataset} &1M &948K &Automatic &PDF &Scientific articles &English \\\hline
\textit{UniTabBank} (ours) &55,443 &82,114 &Semi automatic &PDF, Scanned, &Annual reports, Books, &28 languages --- English,   \\
& & & &Photographed & Magazines, Newspapers & Arabic, Urdu, Hindi, etc.   \\\hline
\end{tabular}
\caption{Shows table detection benchmark datasets along with \textbf{UniTabBank}. A.M. denotes the annotation mechanism.}\label{tab:comparison_existing}
\end{table*}

\begin{itemize}
\item \textbf{Limited Domain Diversity:} Most datasets are domain-specific --- e.g., \textit{ICDAR}~\cite{icdar2013_dataset} (government), \textit{DeepFigures}~\cite{deepfigures_dataset} (scientific), \textit{TableBank}~\cite{tablebank_dataset} (Word/LaTeX), and \textit{PubTables-1M}~\cite{pubtables_dataset} (PMCOA) --- limiting generalization to diverse real-world documents like invoices, magazines, and books (see Table~\ref{tab:comparison_existing}).

\item \textbf{Language Bias:} Most datasets are predominantly in English, with few exceptions like \textit{Marmot}~\cite{marmot_dataset}, \textit{TableBank}~\cite{stdw_dataset}, and \textit{STDW}~\cite{stdw_dataset} (see Table~\ref{tab:comparison_existing}), limiting progress in multi-lingual and low-resource settings.

\item \textbf{Lack of Layout Variability:} Datasets like \textit{TableBank}~\cite{tablebank_dataset}, \textit{PubTables-1M}~\cite{pubtables_dataset}, and \textit{DeepFigures}~\cite{deepfigures_dataset} focus on structured layouts (e.g., scientific articles), offering limited coverage of complex or irregular formats found in magazines, newspapers, and bank statements --- hindering cross-layout generalization.

\item \textbf{Document Source Homogeneity:} Datasets such as \textit{DeepFigures}~\cite{deepfigures_dataset}, \textit{TableBank}~\cite{tablebank_dataset}, and \textit{PubTables-1M}~\cite{pubtables_dataset} rely heavily on sources like arXiv and PMCOA, resulting in stylistic and structural homogeneity that can lead to overfitting and poor generalization to out-of-distribution documents.

\item \textbf{Lack of Diverse Table Styles:} Another common shortcoming is the lack of diverse table styles, such as borderless or irregular tables, which are underrepresented outside \textit{TNCR}~\cite{tncr_dataset}.

\item \textbf{Data Volume Imbalance:} While datasets like \textit{DeepFigures}~\cite{deepfigures_dataset}, \textit{TableBank}~\cite{tablebank_dataset}, and \textit{PubTables-1M}~\cite{pubtables_dataset} provide large-scale data, others such as \textit{ICDAR-2013}~\cite{icdar2013_dataset} and \textit{Marmot}~\cite{marmot_dataset} are small, limiting their effectiveness for training deep models (refer Table~\ref{tab:comparison_existing}).

\item \textbf{Lack of Real-world Noise:} Many datasets --- \textit{DeepFigures}~\cite{deepfigures_dataset}, \textit{TableBank}~\cite{tablebank_dataset}, and \textit{PubTables-1M}~\cite{pubtables_dataset} are curated from clean, digital sources (refer Table~\ref{tab:comparison_existing}). Scenarios with scanning artifacts or degraded print (common in real-world documents) are often absent, affecting real-world applicability.
\end{itemize}

To overcome these limitations, we introduce a new large-scale dataset for table detection, called \textbf{UniTabBank}, designed to be Multi-Lingual, Multi-Layout, Multi-Type, and Multi-Format. \textbf{UniTabBank} offers several key advantages. \textbf{Language and Layout Diversity:} it includes documents in 28 languages --- such as Arabic, Chinese, English, Hindi, Korean, Urdu, etc. and supports both single and multi-column layouts, covering a wide range of real-world layout scenarios. \textbf{Format and Type Coverage:} the dataset spans three document formats (scanned, photographed, and PDF) and four major document types (annual reports, books, magazines, and newspapers). Given the widespread use of scanned and photographed documents, the \textbf{UniTabBank} dataset offers substantial diversity and closely reflects real-world document scenarios. \textbf{Scale and Annotation Quality:} \textbf{UniTabBank} contains 55,443 document page images with 82,114 accurately annotated table instances, offering scale and annotation precision. Several examples of the \textbf{UniTabBank} dataset are shown in Fig.~\ref{fig:enter-label}. In addition, we introduce \textbf{UniTabDet}, a YOLO-based~\cite{khanam2024yolov11} model for accurate and efficient table detection. 

The contributions of this paper are summarized as follows:

\begin{itemize}
\item \textbf{UniTabBank} is the first table detection dataset to combine real-world documents --- captured through photography, scanning, and born-digital documents. It uniquely supports 28 languages, making it the most linguistically diverse resource. With coverage across four representative document types and multiple document layout structures, 

\textbf{UniTabBank} provides a comprehensive foundation for developing robust and generalizable table detection models.

\item We demonstrate the generalization capability of \textbf{UniTabBank} by training \textbf{UniTabDet} on both benchmark-specific datasets and  \textbf{UniTabBank} and evaluating across multiple test benchmarks. Models trained on \textbf{UniTabBank} consistently achieve strong performance across diverse datasets, highlighting its advantage over existing benchmarks.

\item We evaluate the performance of our \textbf{UniTabDet} model across \textbf{nine table detection benchmarks} -- \textit{ICDAR-2013}~\cite{icdar2013_dataset}, \textit{ICDAR-2019}~\cite{icdar2019_dataset}, \textit{UNLV}~\cite{unlv_dataset}, \textit{Marmot}~\cite{marmot_dataset}, \textit{ICT-TD}~\cite{xiao2025revisiting}, \textit{TNCR}~\cite{tncr_dataset}, \textit{STDW}~\cite{stdw_dataset}, \textit{TableBank}~\cite{tablebank_dataset}, and \textit{PubTables-1M}~\cite{pubtables_dataset}. \textbf{UniTabDet} consistently outperforms state-of-the-art methods on all benchmarks, with the exception of \textit{ICDAR-2019}~\cite{icdar2019_dataset}.

\item We conduct a detailed model performance analysis across different document types and languages, offering key insights into their generalization capabilities. Additionally, our ablation studies examine the choice of model architecture, the impact of script, varying IoU thresholds, and model sizes, highlighting trade-offs between detection accuracy and model complexity.
\end{itemize}

\section{Related Work} \label{sec:rw}

\subsection{Table Detection Methods}

Early research on table detection in document images began in 1993 with rule-based methods. Itonori~\cite{itonori1993table} proposed using text-block arrangements and ruled lines, while Chandran and Kasturi~\cite{chandran1993structural} relied on horizontal and vertical line detection. Subsequent works~\cite{hirayama1995method,tupaj1996extracting,hu1999medium,gatos2005automatic,pedro2013using} refined these heuristics, but such methods required extensive manual tuning and lacked generalization across diverse layouts. In 1997, Pyreddy and Croft~\cite{pyreddy1997tinti} introduced techniques using character alignment, holes, and gaps, while Seo \emph{et al.}~\cite{seo2015junction} and Kasar \emph{et al.}~\cite{kasar2013learning} leveraged junction detection. Kasar \emph{et al.} further improved accuracy by integrating junction features with an SVM classifier, signaling a shift toward machine-learning approaches for more robust and scalable table detection.

Hao \emph{et al.}~\cite{hao2016table} first applied convolutional neural networks (CNNs) to classify heuristic-based table-like regions from PDFs as table or non-table. However, their approach is limited by its dependence on heuristic region extraction and its applicability only to non-raster PDFs. TableNet~\cite{paliwal2019tablenet} used FCN~\cite{long2015fully} to detect table and row and column of tables.
TableSense~\cite{dong2019tablesense} is a CNN-based model specifically enhanced for detecting tables in spreadsheet documents, incorporating tailored modifications to handle their unique structure effectively.

Many recent studies have explored the table detection problem. A common approach involves treating tables in visually rich documents as visual objects and applying standard object detection methods to identify them. Gilani \emph{et al.}~\cite{gilani2017table} applied Faster R-CNN~\cite{ren2015faster} for table detection, using distance-transformed images instead of raw documents better to adapt the pre-trained model across diverse document types. Sun \emph{et al.}~\cite{sun2019faster} refined table boundaries by combining corner information with Faster R-CNN outputs, reducing false positives. Due to the limited number of training samples for the table detection problem, transfer learning methods are widely used. Multi-Type-TD-TSR~\cite{fischer2021multi} used Faster R-CNN~\cite{ren2015faster} to extract tables from documents. In~\cite{casado2020benefits}, the authors show that fine-tuning object detection models (Mask R-CNN~\cite{he2017mask}, RetinaNet~\cite{lin2017focal}, SSD~\cite{liu2016ssd}, YOLO~\cite{redmon2016you}) on a closely related domain helps prevent overfitting and improves performance across tasks. CDeC-Net~\cite{agarwal2021cdec} used Cascade Mask R-CNN~\cite{cai2018cascade} that incorporates a dual-backbone architecture for table detection. CascadeTabNet~\cite{prasad2020cascadetabnet}, built on Cascade Mask R-CNN~\cite{cai2018cascade} with an HRNet~\cite{wang2020deep} backbone, employs two-stage transfer learning and data augmentation. Similarly, TableDet~\cite{fernandes2022tabledet}, based on Cascade R-CNN~\cite{cai2018cascade}, introduces Table-Aware Cutout augmentation and a two-step transfer learning strategy to boost performance. Xiao \emph{et al.}~\cite{xiao2023table} employed SparseR-CNN~\cite{sun2021sparse} as the base model and enhanced it with Noise-Augmented Region Proposal Generation, Many-to-One Label Assignment, and a Decoupled IoU strategy to improve the accuracy of table detection.

In addition to two-stage detectors, one-stage methods like YOLO~\cite{redmon2016you} and its variants have also been applied to table detection. YOLOv3-TD~\cite{huang2019yolo} builds on YOLOv3~\cite{redmon2018yolov3}, introducing adaptive modifications such as optimized anchor selection and an improved post-processing pipeline. Beyond one-stage and two-stage methods, transformer-based models like DETR~\cite{carion2020end}, ViT~\cite{dosovitskiy2020image}, and Deformable-DETR~\cite{zhu2020deformable} have also been explored for table detection in Table-Transformer~\cite{pubtables_dataset}, TransTab~\cite{wang2025transtab}, and TNCR~\cite{tncr_dataset}. 

\subsection{Datasets for Table Detection}

Several benchmarks support table detection research. The \textit{ICDAR-2013} dataset~\cite{icdar2013_dataset} contains 238 pages from 67 government PDFs (EU and US), with 150 tables annotated as rectangular regions. The \textit{UNLV} dataset~\cite{unlv_dataset} offers 1,639 scanned images from diverse sources, with 558 table zones annotated at both table and cell levels. \textit{DeepFigures}~\cite{deepfigures_dataset} provides 5.5M scientific pages from arXiv and PubMed, including 1.4M tables and 4M figures, supporting large-scale analysis. The \textit{ICDAR-2019} dataset~\cite{icdar2019_dataset} includes 2,439 images from historical and modern documents, with annotations for table regions and cell structures in scanned and digital formats. 

The \textit{Marmot} dataset~\cite{marmot_dataset} features 2,000 bilingual PDF pages (Chinese and English) with diverse layouts and table styles, supporting both detection and structure recognition. The \textit{TNCR} dataset~\cite{tncr_dataset} contains a mix of scanned and digital documents across multiple domains, annotated for bordered and borderless tables --- highlighting the challenge of detecting tables lacking visible boundaries. The \textit{STDW}~\cite{stdw_dataset} dataset comprises 7,294 document images containing tables sourced from a wide range of domains, including electronic component datasheets, material safety data sheets, product safety sheets, billing invoices, research papers, financial reports, and books. The \textit{ICT-TD} dataset~\cite{xiao2025revisiting} comprises 5,000 PDF images collected from documents related to Information and Communication Technology (ICT) products and services. The \textit{CamCap}~\cite{camcap_dataset} comprises 85 camera-captured images, testing detection robustness on curved and flat surfaces. 

The \textit{TableBank}~\cite{tablebank_dataset} is a large-scale dataset with 417K labeled tables from Word and LaTeX documents (2014–2018), with 145K pages offering structure-level annotations. The \textit{PubTables-1M}~\cite{pubtables_dataset} comprises nearly one million tables with detailed header and spatial annotations, supporting various input modalities and addressing annotation inconsistencies through canonicalization. The \textit{CTE} dataset~\cite{cte_dataset} includes 75K annotated scientific pages (35K tables), combining annotations from \textit{PubTables-1M}~\cite{pubtables_dataset} and \textit{PubLayNet}~\cite{publaynet_dataset}, and extending them with new CTE-specific classes. 

\begin{table*}[!ht]
\centering
\small
\begin{tabular}{l r r r r | l r r r r} \hline
\textbf{Document Type} &\multicolumn{4}{c|}{\textbf{Image}} &\textbf{Document Type} &\multicolumn{4}{c}{\textbf{Table}} \\
  & Total &Training &Validation &Test &  &Total &Training &Validation &Test \\
  &number &number &number &number & &number &number &number &number \\\hline
Annual Report &30573 &18344 &3078 &9151 &Annual Report &44456 &26639 &4459 &13358 \\
Book &11894 &7148 &1215 &3531 &Book &15827 &9453 &1574 &4800 \\
Magazine &9927 &5955 &1012 &2960 &Magazine &13020 &7784 &1310 &3926 \\
Newspaper &3049 &1786 &308 &955 &Newspaper &8811 &4862 &838 &3111 \\\hline
Total &55443 &33233 &5613 &16597 &Total &82114 &48738 &8181 &25195 \\\hline
\end{tabular}
\caption{Shows summary of table frequencies across different document categories and their distribution within each dataset split of \textbf{UniTabBank} dataset.}\label{tab:datastat}
\end{table*}

\section{UniTabBank Dataset}

The \textbf{UniTabBank} dataset comprises a total of \textbf{55,443 document images}, organized into four primary categories based on content and layout: \textbf{Annual Report (55\%), Book (21\%), Magazine (18\%), and Newspapers (6\%)}. These document images are available in three formats: \textbf{PDFs, photographed documents, and scanned documents}. The dataset spans \textbf{28 languages}, including \textit{Arabic, Assamese, Bengali, Bodo, Chinese, English, Farsi, French, Gujarati, Hindi, Indonesian, Japanese, Kannada, Korean, Malayalam, Manipuri, Marathi, Nepali, Oriya, Punjabi, Sanskrit, Sinhala, Spanish, Tamil, Telugu, Thai, Urdu}, and \textit{Vietnamese}. In total, the dataset contains \textbf{82,114 annotated table instances}. Tables exhibit a wide variety of table layout structures, including (i) bordered tables with complete row and column separators, (ii) bordered tables without row and column separators, (iii) borderless tables with row and column separators, (iv) bordered tables with partial separators, (v) tables containing merged cells, and (vi) tables without merged cells.

The \textbf{UniTabBank} dataset is constructed through a carefully stratified sampling strategy to maximize diversity and generalization. It spans 28 languages, four document categories (annual reports, books, magazines, and newspapers), and three acquisition modes (PDFs, scanned copies, and photographed documents). For each language–category combination, documents were sourced from multiple public repositories and publishers to minimize domain bias\footnote{\textit{A complete list of sources is provided in Appendix A of the supplementary material.}}. This systematic approach ensures that \textbf{UniTabBank} captures a broad spectrum of layouts, visual qualities, and content types, making it a robust and representative benchmark for cross-domain table detection research. The origin and composition of each subset are detailed below.

\begin{itemize}
\item The \textbf{Annual Report} subset comprises \textbf{30,573 document images} across \textbf{19 languages}: Arabic, Bengali, Chinese, English, French, Gujarati, Hindi, Indonesian, Japanese, Kannada, Korean, Malayalam, Marathi, Oriya, Sinhala, Spanish, Tamil, Thai, and Vietnamese. The corresponding PDFs were sourced from various public repositories and archives. These PDFs were subsequently converted into document images. This subset contains a total of \textbf{44,456 annotated table instances}.      

\item The \textbf{Book} subset comprises \textbf{11,894 scanned document images} from textbooks spanning four educational levels --- elementary, middle school, high school, and college and covering \textbf{29 subjects} such as Mathematics, Physics, Chemistry, Biology, History, Geography, Politics, Economics, Social Science, and Computer Science. The subset represents content in \textbf{19 languages}: Arabic, Assamese, Bengali, Bodo, English, Farsi, Gujarati, Hindi, Kannada, Malayalam, Manipuri, Marathi, Nepali, Oriya, Punjabi, Sanskrit, Tamil, Telugu, and Urdu. In total, it includes \textbf{15,827 annotated table instances}.

\item The \textbf{Magazine} subset contains \textbf{9,927} document images sourced from both PDF-format magazines and scanned pages, collected from multiple platforms. It includes 13,020 annotated table instances and content in \textbf{13 languages}: Assamese, Bengali, English, Gujarati, Hindi, Kannada, Malayalam, Marathi, Oriya, Punjabi, Tamil, Telugu, and Urdu. 

\item The \textbf{Newspaper} subset includes \textbf{3049} document images in PDF format, sourced from various publishers and photographed samples. It covers \textbf{12 languages} --- Bengali, English, Gujarati, Hindi, Kannada, Malayalam, Marathi, Oriya, Punjabi, Tamil, Telugu, and Urdu and contains a total of \textbf{8,811 annotated table instances}.

To ensure fair evaluation, we divided the dataset into training, validation, and test sets following a \textbf{7:1:2 ratio}. We maintained a balanced distribution of label (\textit{table}) across all three sets. Table~\ref{tab:datastat} provides a summary of table frequencies across different document categories and their distribution within each dataset split\footnote{\textit{For detailed language-wise table frequencies and additional visual examples, refer to Appendix B in the supplementary material.}}.
\end{itemize}

\subsection{Data Annotation}

We adopt a two-stage framework for annotating tables in document images: (i) automatic detection and (ii) manual verification and correction. Initially, we employ DocLayOut-YOLO~\cite{zhao2024doclayout} to automatically detect tables within the document images. The manual verification stage is carried out by five trained annotators with prior experience in document annotation. Each annotator follows a detailed guideline that specified how to correct bounding boxes, handle borderline cases (e.g., tables without borderlines), and resolve ambiguous table boundaries. To ensure quality, we adopt a two-pass verification protocol: an independent second annotator re-checks a random 20\% of the samples. The measured inter-annotator agreement (IoU $>$ 0.9) is consistently high, confirming reliability and the high quality of the annotations. The annotation files follow the Pascal VOC annotation format~\cite{everingham2010pascal} for object detection.

\section{Experiments}

\paragraph{Baseline and Implementation Details:}

Our baseline \textbf{UniTabDet} is built on the \textbf{YOLOv11 architecture}~\cite{khanam2024yolov11}. YOLOv11 is the latest advancement in the YOLO family, designed for efficient and accurate real-time object detection. Its architecture introduces key innovations such as the C3k2 block, SPPF (Spatial Pyramid Pooling), and C2PSA (Parallel Spatial Attention), which improve feature extraction and attention to important regions. The model supports multiple tasks beyond detection, including instance segmentation, pose estimation, image classification, and oriented object detection. With variants ranging from nano to extra-large, YOLOv11 balances speed, accuracy, and parameter efficiency, making it versatile for edge devices and high-performance computing applications. All experiments are conducted using four NVIDIA GeForce RTX 2080 Ti GPUs (each with 12 GB memory). We train the model for 300 epochs using an input resolution of 1280 and a batch size 8. The training setup includes a learning rate 0.01, weight decay of 0.0005, and momentum of 0.937.

\paragraph{Datasets:}

We use nine table detection (TD) benchmarks --- \textit{ICDAR-2013}~\cite{icdar2013_dataset}, \textit{UNLV}~\cite{unlv_dataset}, \textit{ICDAR-2019}~\cite{icdar2019_dataset}, \textit{Marmot}~\cite{marmot_dataset}, \textit{TNCR}~\cite{tncr_dataset}, \textit{STDW}~\cite{stdw_dataset}, \textit{ICT-TD}~\cite{xiao2025revisiting}, \textit{TableBank}~\cite{tablebank_dataset}, and \textit{PubTables-1M}~\cite{pubtables_dataset}. 

\paragraph{Evaluation Metrices:}

We assess model performance using standard evaluation metrics: precision (P), recall (R), and F1 score~\cite{icdar2019_dataset,agarwal2021cdec,wang2025transtab}, calculated at various Intersection-over-Union (IoU) thresholds. To provide a holistic view of detection quality, we also report the weighted average F1 score~\cite{icdar2019_dataset,xiao2023table} and average precision metrics --- AP\textsubscript{50}, AP\textsubscript{75}, and mean AP over the IoU range [0.50–0.95]~\cite{stdw_dataset,pubtables_dataset}\footnote{\textit{For further details, see Appendix C in the supplementary material}.}. 

\section{Result Analysis}

\subsection{Generalization Capability of UniTabBank}

Training on benchmark-specific datasets typically yields the best in-domain accuracy, but such models fail to generalize to unseen domains. \textbf{UniTabBank} is designed to overcome this limitation by offering document linguistic, layout, type, and format diversity. To validate this, we trained \textbf{UniTabDet} (YOLOv11-based) on both benchmark-specific datasets and \textbf{UniTabBank}, and evaluated across multiple test benchmarks. Results in Table~\ref{tab:cross_dataset} show that while in-domain training achieves near-perfect accuracy (e.g., \textit{PubTables} $\rightarrow$ \textit{PubTables}: AP=0.989, \textit{TableBank} $\rightarrow$ \textit{TableBank}: AP=0.958, \textbf{UniTabBank} $\rightarrow$ \textbf{UniTabBank}: AP=0.959), these models perform poorly on unseen datasets (e.g., \textit{PubTables} $\rightarrow$ \textit{UNLV}: AP=0.417, \textit{TableBank} $\rightarrow$ \textit{UNLV}: AP=0.288). In contrast, \textbf{UniTabBank}-trained models achieve consistently high performance across diverse benchmarks (e.g., AP=0.826 on \textit{PubTables}, AP=0.899 on \textit{TableBank}, AP=0.773 on \textit{UNLV}, AP=0.928 on \textit{STDW}), often outperforming single-benchmark models. Other datasets, such as \textit{ICT-TD}, \textit{TNCR}, and \textit{ICDAR-2019}, provide moderate cross-domain robustness (AP$\approx$0.80 - 0.88) but do not match \textbf{UniTabBank}'s breadth. These findings highlight the generalization capability of \textbf{UniTabBank}\footnote{\textit{Additional
cross-benchmark dataset results are provided in Appendix D of the supplementary material}.}.

\begin{table}[!ht]
\centering
\small
\begin{tabular}{l|l|c|c|c} \hline
\textbf{Training Set}  &\textbf{Test Set} &\textbf{AP\textsubscript{50}} &\textbf{AP\textsubscript{75}} &\textbf{AP} \\ \hline
\textit{PubTables}  & &\textbf{0.994} &\textbf{0.994} &\textbf{0.989} \\ 
\textit{TableBank}  & &0.863 &0.734 &0.665 \\ 
\textbf{UniTabBank} &\textit{PubTables} &\underline{0.993} &\underline{0.947} &0.826 \\
\textit{ICT-TD}     & &0.981 &0.933 &\underline{0.828} \\ 
\textit{TNCR}       & &0.985 &0.916 &0.810 \\  
\textit{ICDAR-2019}  & &0.985 &0.924 &0.821 \\\hline\hline 
\textit{PubTables}   & &0.840 &0.719 &0.606 \\ 
\textit{TableBank}   & &\textbf{0.980} &\textbf{0.973} &\textbf{0.958} \\ 
\textbf{UniTabBank}  &\textit{TableBank} &\underline{0.933} &\underline{0.921} &\underline{0.899} \\
\textit{ICT-TD}      & &0.921 &0.898 &0.865 \\
\textit{TNCR}        & &0.916 &0.895 &0.871 \\ 
\textit{ICDAR-2019}   & &0.916 &0.893 &0.859 \\\hline\hline  
\textit{PubTables}  & &0.599 &0.523 &0.439 \\ 
\textit{TableBank}  & &0.742 &0.694 &0.661 \\
\textbf{UniTabBank} &\textbf{UniTabBank} &\textbf{0.981} &\textbf{0.971} &\textbf{0.959} \\
\textit{ICT-TD}     & &0.877 &\underline{0.830} &\underline{0.797} \\
\textit{TNCR}       & &0.851 &0.793 &0.767 \\
\textit{ICDAR-2019}  & &\underline{0.878} &0.828 &0.794 \\\hline\hline
\textit{PubTables}    & &0.604 &0.498 &0.417 \\ 
\textit{TableBank}    & &0.391 &0.314 &0.288 \\
\textbf{UniTabBank}   &\textit{UNLV} &\textbf{0.914} &\textbf{0.854} &\textbf{0.773} \\
\textit{ICT-TD}       & &0.663 &0.568 &0.500 \\
\textit{TNCR}         & &\underline{0.806} &\underline{0.723} &\underline{0.635} \\ 
\textit{ICDAR-2019}    & &0.729 &0.653 &0.568 \\\hline\hline
\textit{PubTables}    & &0.699 &0.594 &0.519 \\
\textit{TableBank}    & &0.675 &0.642 &0.632 \\ 
\textbf{UniTabBank}   &\textit{STDW} &\textbf{0.964} &\textbf{0.949} &\textbf{0.928} \\
\textit{ICT-TD}       & &0.926 &0.895 &0.875 \\
\textit{TNCR}         & &0.888 &0.853 &0.830 \\ 
\textit{ICDAR-2019}    & &\underline{0.929} &\underline{0.897} &\underline{0.879} \\\hline
\end{tabular}
\caption{Cross-benchmark evaluation of \textbf{UniTabDet} trained on different datasets and tested across multiple benchmarks. Models trained on benchmark-specific datasets achieve high in-domain accuracy but generalize poorly, whereas the models trained with \textbf{UniTabBank} achieve consistently strong cross-domain performance. Bold and underlined values represent the best and second-best results, respectively.}\label{tab:cross_dataset}
\end{table}

\subsection{Comparison with SOTA on TD Benchmarks}

Table~\ref{tab:result_tablebank} shows that \textbf{UniTabDet}$^{\dagger}$, fine-tuned using only 20,000 images from the \textit{TableBank} dataset, outperforms the leading method CascadeTabNet~\cite{prasad2020cascadetabnet} by 2.1\%, demonstrating strong performance with limited supervision. Table~\ref{tab:result_pubtables} presents results on the \textit{PubTables-1M} dataset, showing that our fine-tuned \textbf{UniTabDet}$^{\dagger}$ --- trained with only 20,000 samples --- outperforms the state-of-the-art Table-Transformer~\cite{pubtables_dataset} by 2.4\%\footnote{\textit{Additional
quantitative results are provided in Appendix E, and visual
samples in Appendix F of the supplementary material.}}. 

\begin{table}[!ht]
\centering
\small
\addtolength{\tabcolsep}{-2.5pt}
\begin{tabular}{l |l r|r r r} \hline
\textbf{Method} &\multicolumn{2}{c|}{\textbf{Train}} &\multicolumn{3}{c}{\textbf{Test: \textit{TableBank}}} \\\cline{2-6}
 &\textbf{Dataset} &\textbf{\#Image} &\multicolumn{3}{c}{\textbf{Word+Latex}} \\\cline{4-6}
& & &\textbf{P} &\textbf{R} &\textbf{F1} \\\hline
Li \emph{et al.}~\cite{tablebank_dataset} &\textit{TableBank}  &260582  &\textbf{0.966} &0.899 &0.931 \\
CTabNet~\cite{prasad2020cascadetabnet} &\textit{TableBank} &260582  &0.929 &0.957 &\underline{0.943} \\  
CDeC-Net~\cite{agarwal2021cdec} &\textit{TableBank} &260582 &0.934 &0.924 &0.929 \\\hline
\textbf{UniTabDet} &\textbf{UniTabBank} &55,443  &0.909 &\underline{0.965} &0.936 \\
\textbf{UniTabDet}$^{\dagger}$ &\textit{TabelBank} &20000 &\underline{0.949} &\textbf{0.979} &\textbf{0.964} \\\hline
\end{tabular}
\caption{Performance evaluation on \textit{TableBank} using precision (P), recall (R) and F1 score at IoU=0.5. $\dagger$ models fine-tuned with only on 20K samples from \textit{TableBank}. Bold and underlined values indicate the best and second-best results, respectively.}\label{tab:result_tablebank}
\end{table}

\begin{table}[!ht]
\centering
\small
\addtolength{\tabcolsep}{-5.0pt}
\begin{tabular}{l|l r|c c c} \hline
\textbf{Model} &\multicolumn{2}{c|}{\textbf{Train}} &\multicolumn{3}{c}{\textbf{Test: \textit{PubTables}}} \\\cline{2-6}
 &\textbf{Dataset} &\textbf{\#Image}  &$\mathbf{AP_{50}}$ &$\mathbf{AP_{75}}$ &$\mathbf{AP}$ \\\hline
Table-Transformer~\cite{pubtables_dataset} &\textit{PubTables} &460,589  &\textbf{0.995} &\underline{0.989} &\underline{0.970}\\ 
TabSniper~\cite{trivedi2024tabsniper} &\textit{BankTabNet} &9724  &0.939 &0.906 &0.852 \\
ClusterTabNet~\cite{polewczyk2024clustertabnet} &\textit{PubTables} &460,589 &0.990 &- &0.989\\ \hline 
\textbf{UniTabDet} &\textbf{UniTabBank} &55,443  &0.993  &0.947 &0.826 \\ 
UniTabDet$^{\dagger}$ &\textit{PubTables} &20,000    &\textbf{0.995}  &\textbf{0.995} &\textbf{0.994} \\ \hline
\end{tabular}
\caption{Performance evaluation on \textit{PubTables-1M} using object detection metrics. $\dagger$ models fine-tuned on
the \textit{PubTables-1M} dataset. Bold and underlined values indicate the best and second-best results, respectively.} \label{tab:result_pubtables}
\end{table}

\begin{figure}[!ht]
\centerline{
\fbox{\includegraphics[width=0.13\textwidth,height=0.145\textwidth]{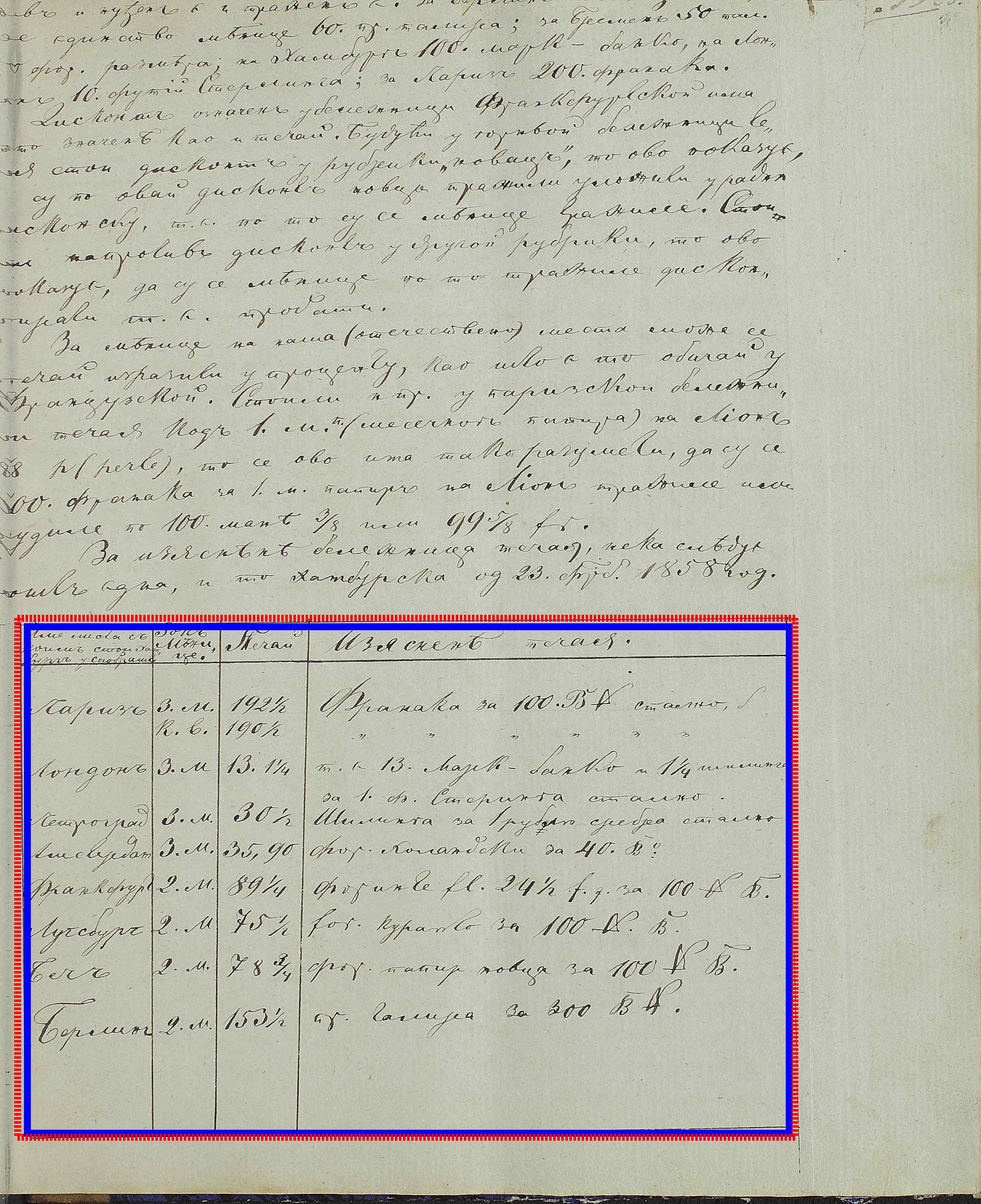}}
\hspace{0.0001\textwidth}
\fbox{\includegraphics[width=0.13\textwidth,height=0.145\textwidth]{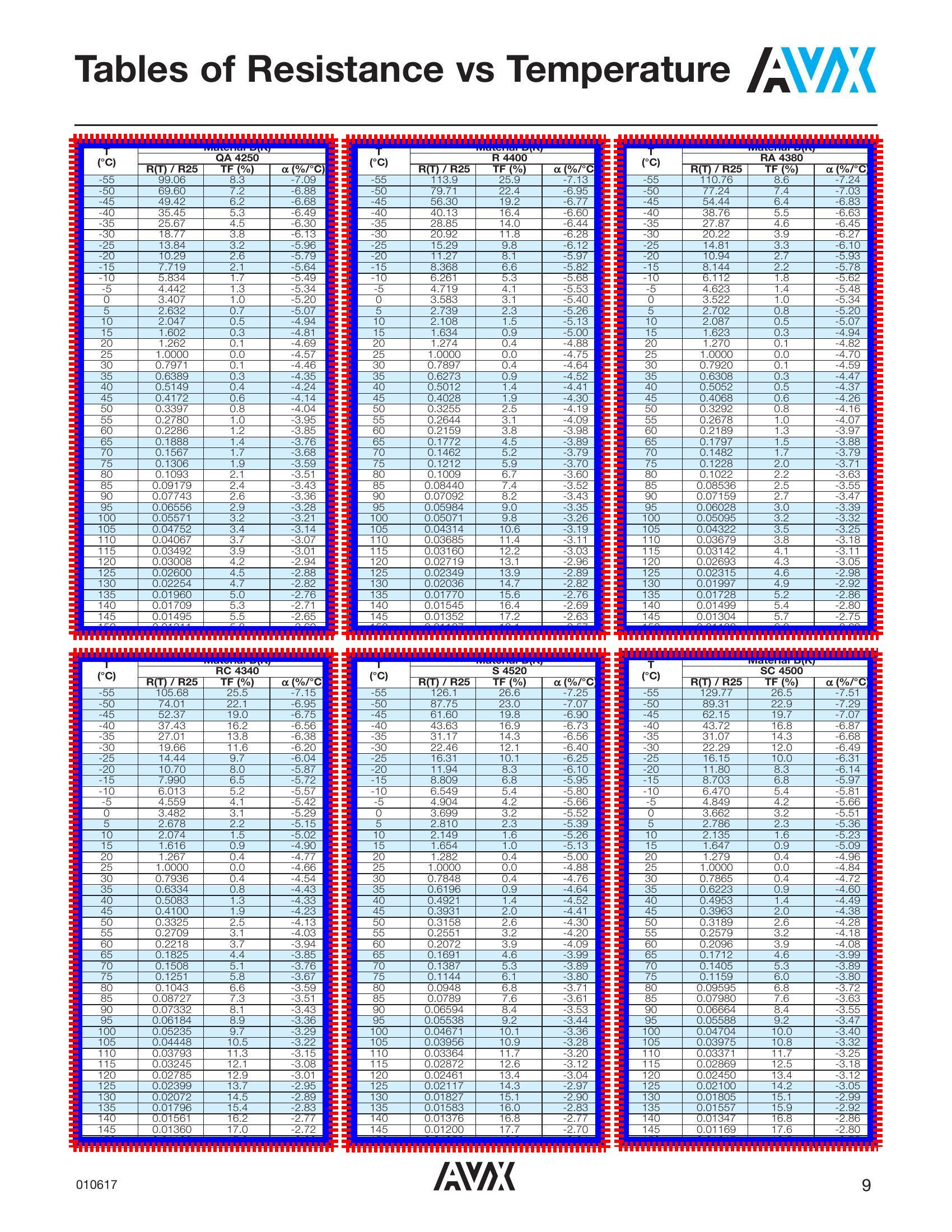}}
\hspace{0.0001\textwidth}
\fbox{\includegraphics[width=0.13\textwidth,height=0.145\textwidth]{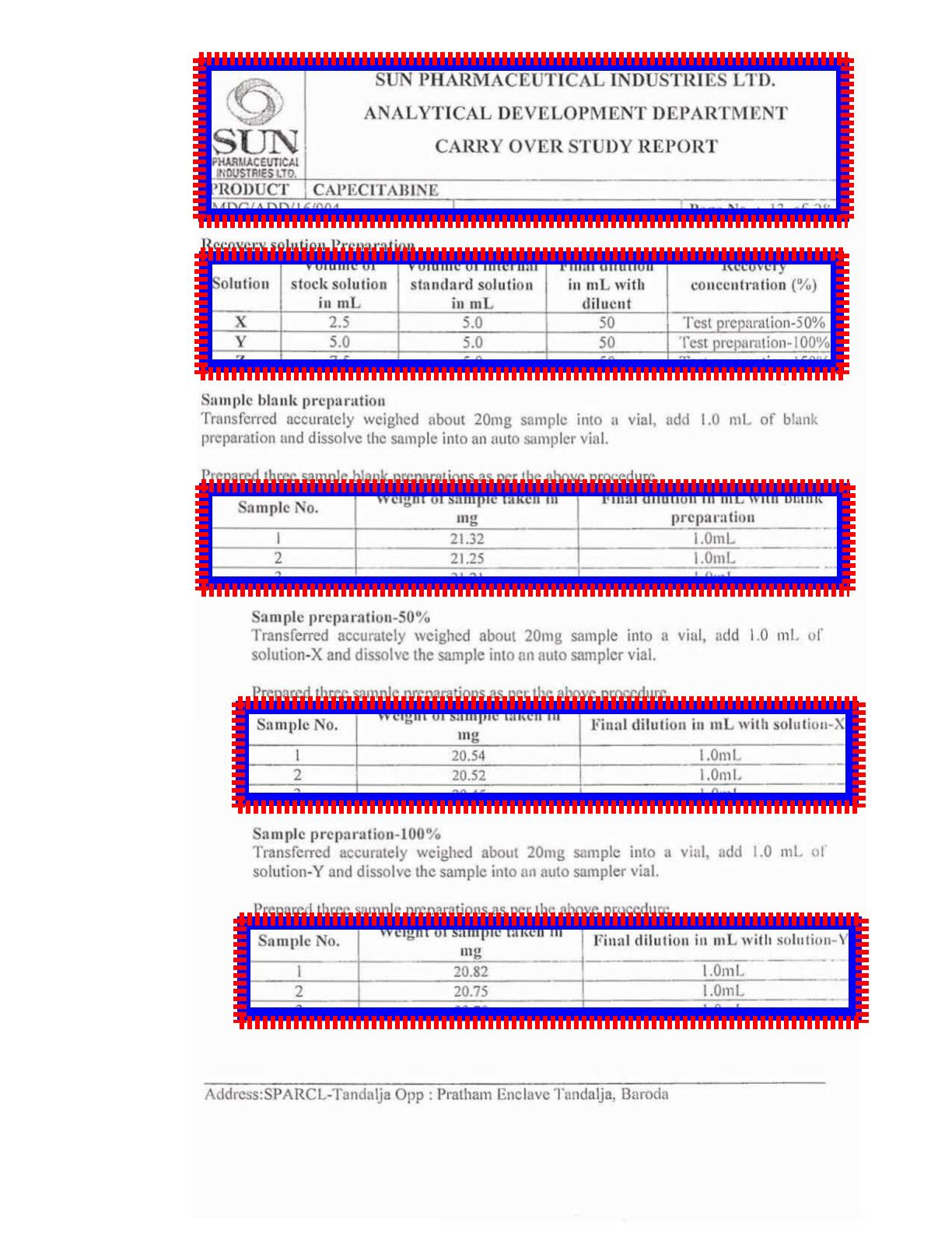}}}
\centerline{\textit{ICDAR-2019}\hspace{0.1\textwidth}\textit{ICT-TD}\hspace{0.1\textwidth}\textit{TNCR}}
\vspace{0.003\textwidth}
\centerline{
\fbox{\includegraphics[width=0.13\textwidth,height=0.145\textwidth]{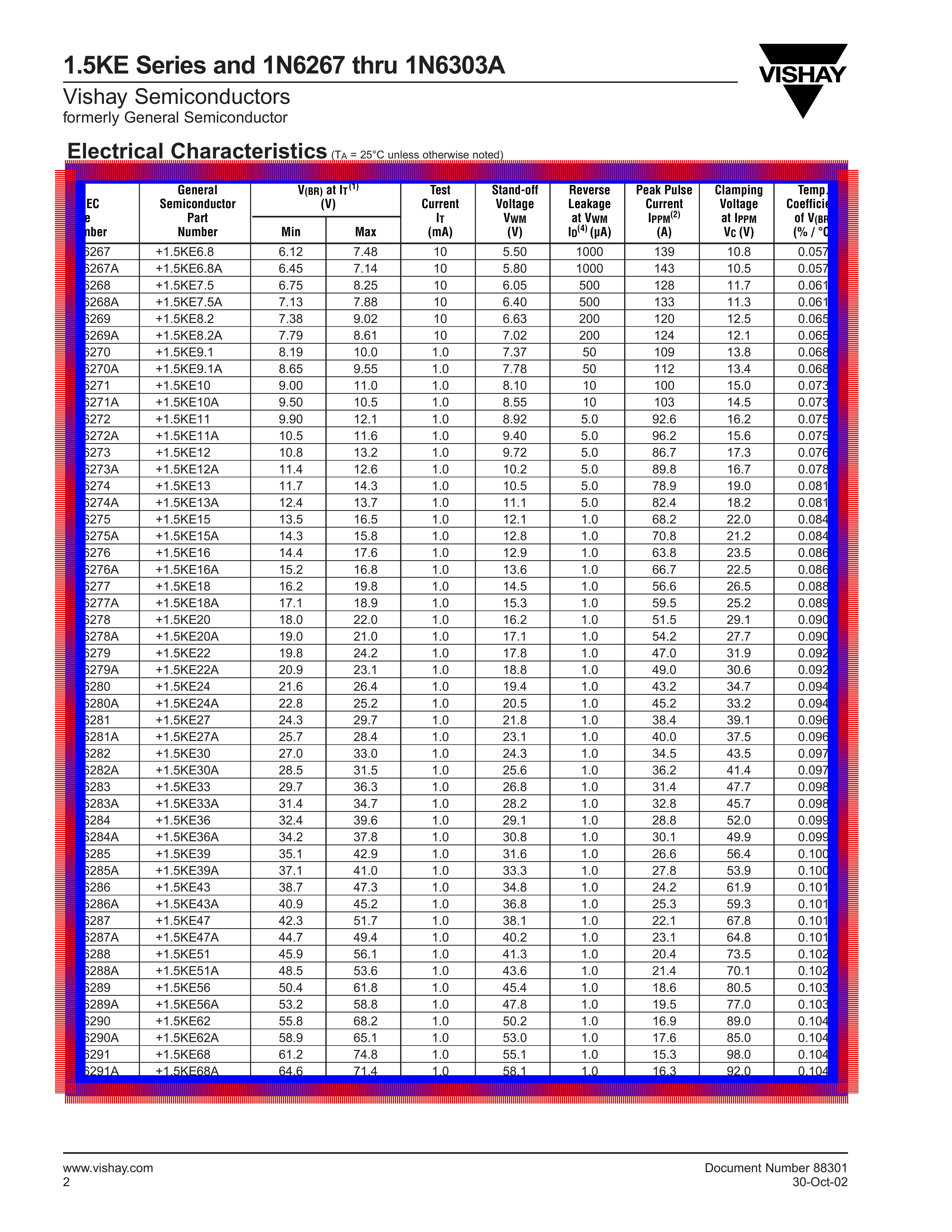}}
\hspace{0.0001\textwidth}
\fbox{\includegraphics[width=0.13\textwidth,height=0.145\textwidth]{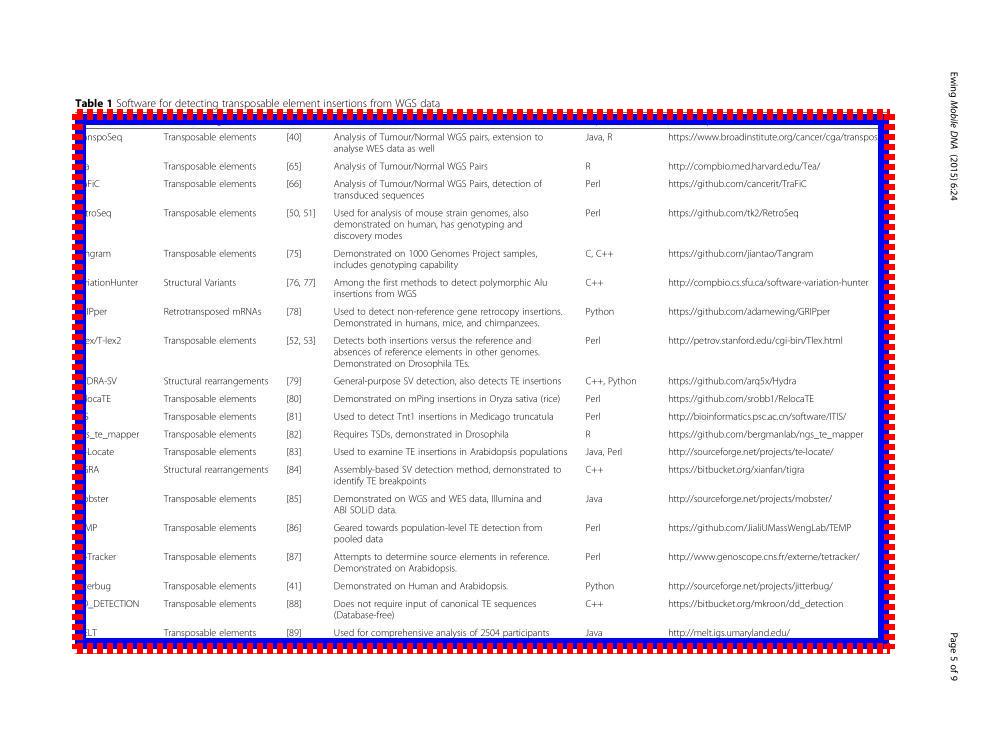}}
\hspace{0.0001\textwidth}
\fbox{\includegraphics[width=0.13\textwidth,height=0.145\textwidth]{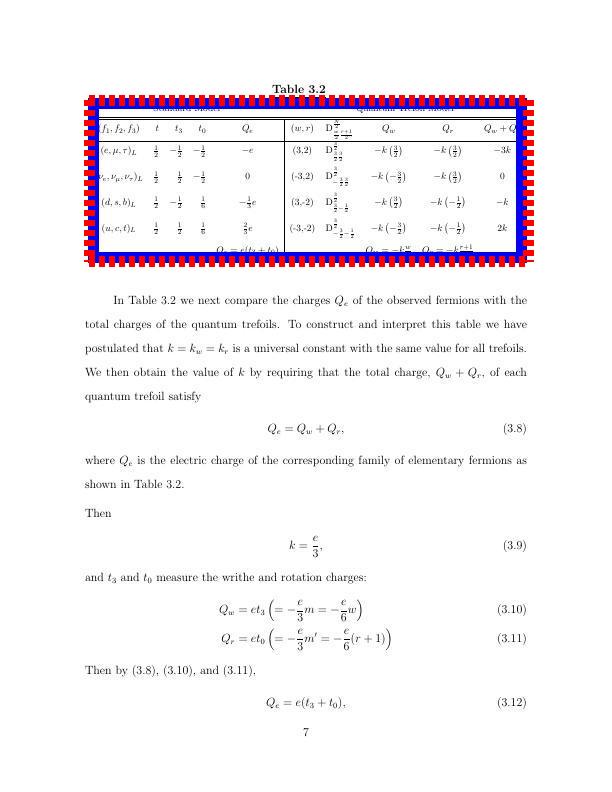}}}
\centerline{STDW\hspace{0.1\textwidth}PubTables\hspace{0.1\textwidth} TableBank}
\vspace{0.003\textwidth}
\centerline{
\fbox{\includegraphics[width=0.13\textwidth,height=0.145\textwidth]{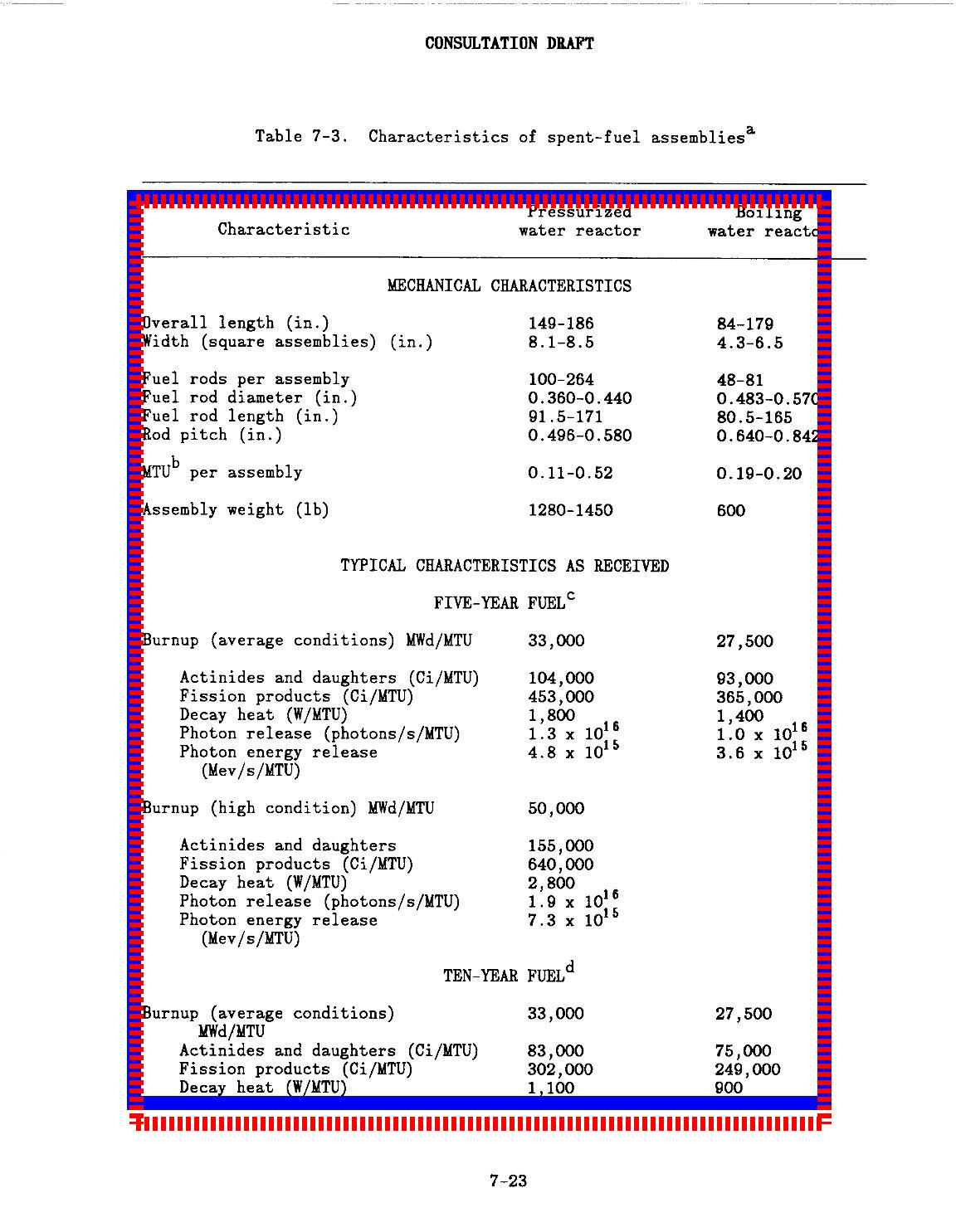}}
\hspace{0.0001\textwidth}
\fbox{\includegraphics[width=0.13\textwidth,height=0.145\textwidth]{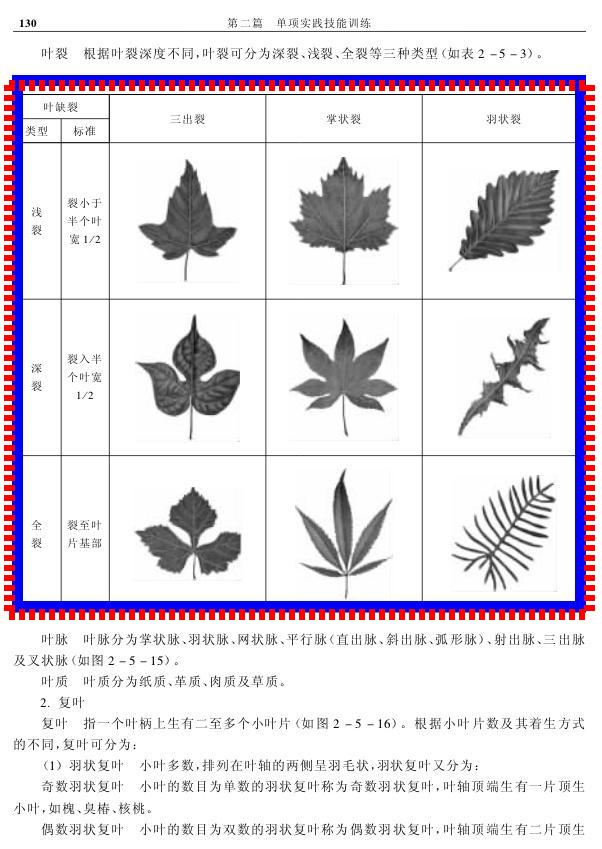}}
\hspace{0.0001\textwidth}
\fbox{\includegraphics[width=0.13\textwidth,height=0.145\textwidth]{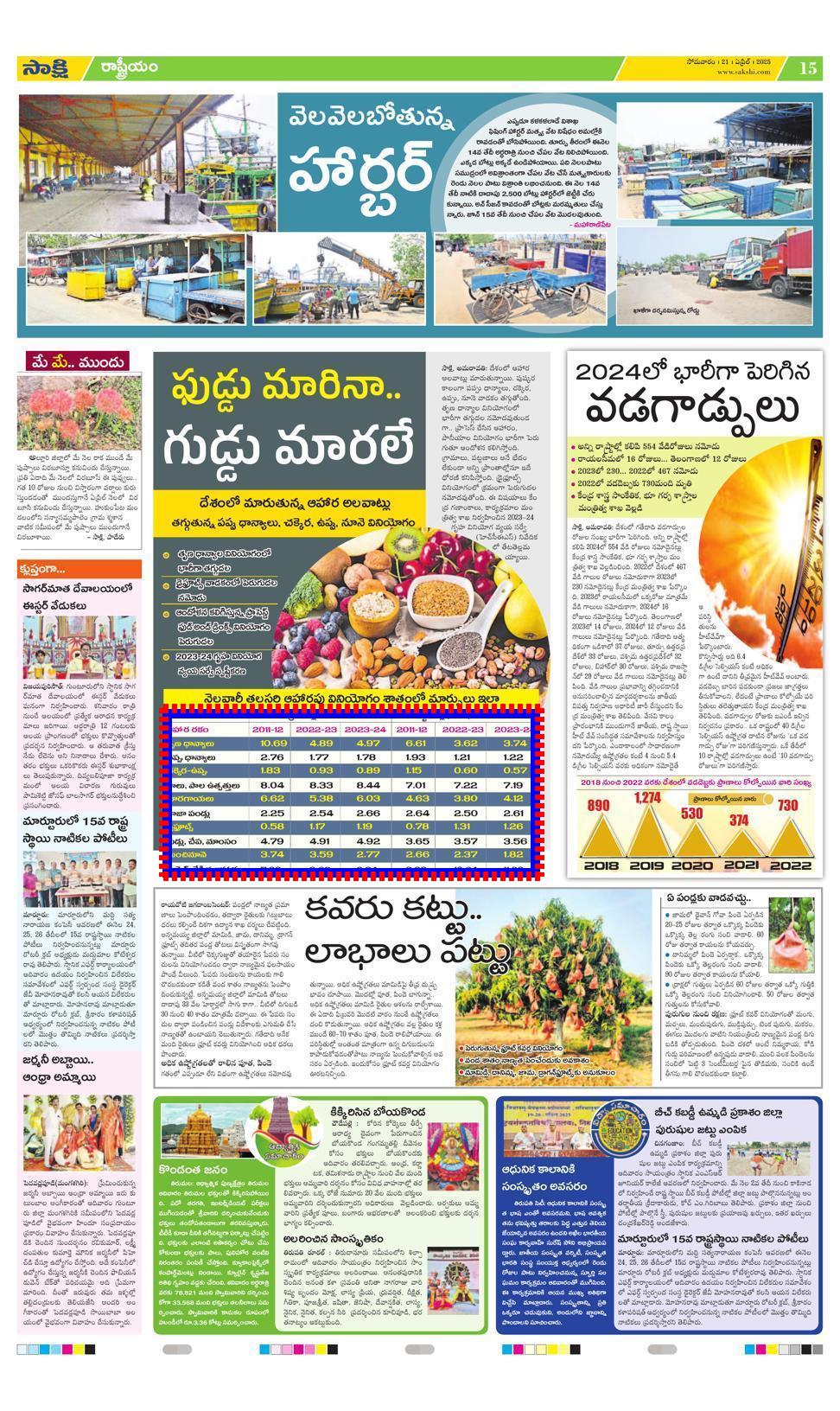}}}
\centerline{\textit{UNLV}\hspace{0.09\textwidth}\textit{Marmot}\hspace{0.08\textwidth}\textbf{UniTabBank}}
\caption{Shows visual results of multiple benchmarks using \textbf{UniTabDet}. The red dotted box represents the detected tables by \textbf{UniTabDet}, while the blue boxes indicate corresponding ground truths.}
\label{fig:visual_result}
\end{figure}

\subsection{Analysis on Failure Cases}

\begin{figure}[!ht]
\centerline{
\fbox{\includegraphics[width=0.13\textwidth,height=0.14\textwidth]{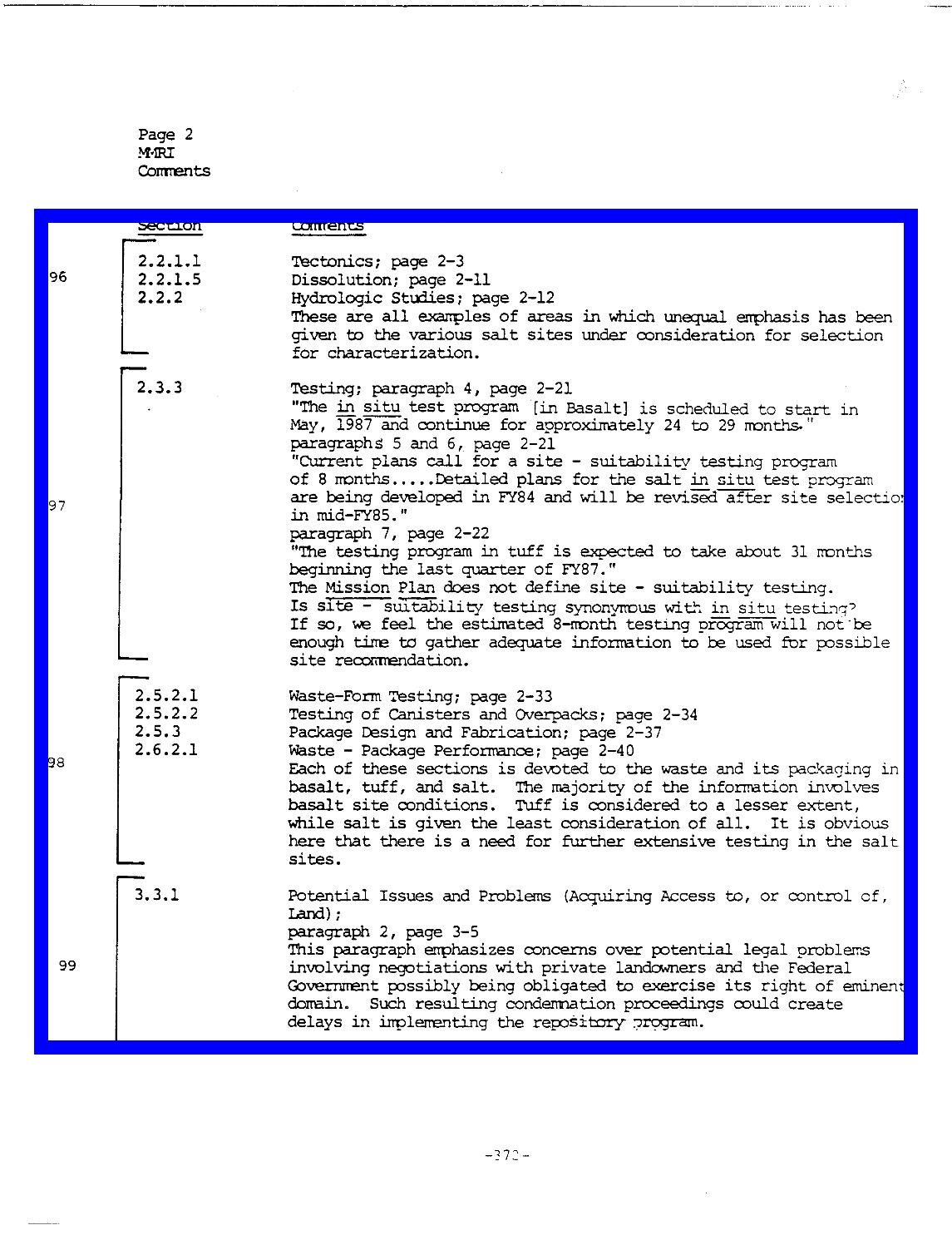}}
\hspace{0.0001\textwidth}
\fbox{\includegraphics[width=0.13\textwidth,height=0.14\textwidth]{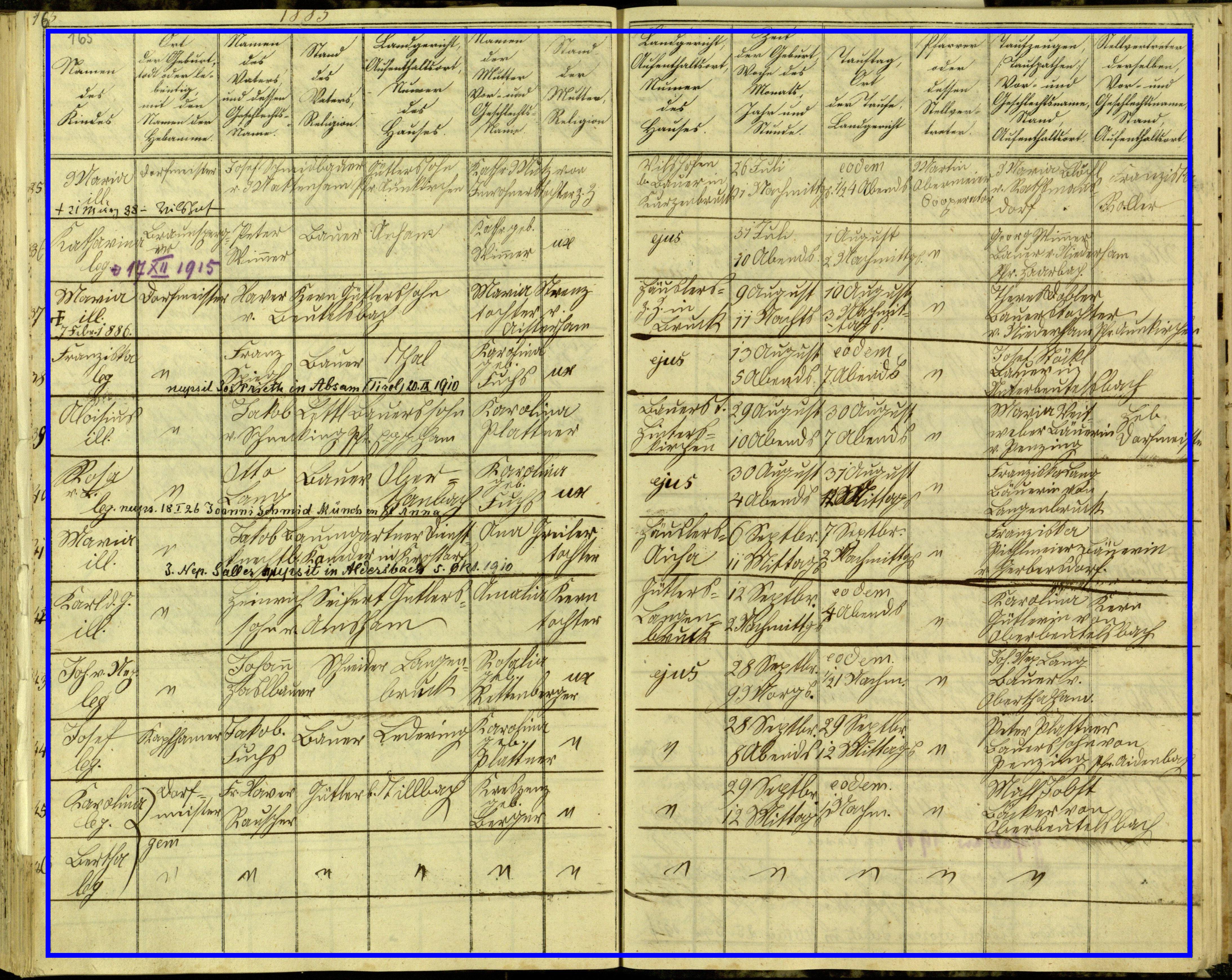}}
\hspace{0.0001\textwidth}
\fbox{\includegraphics[width=0.13\textwidth,height=0.14\textwidth]{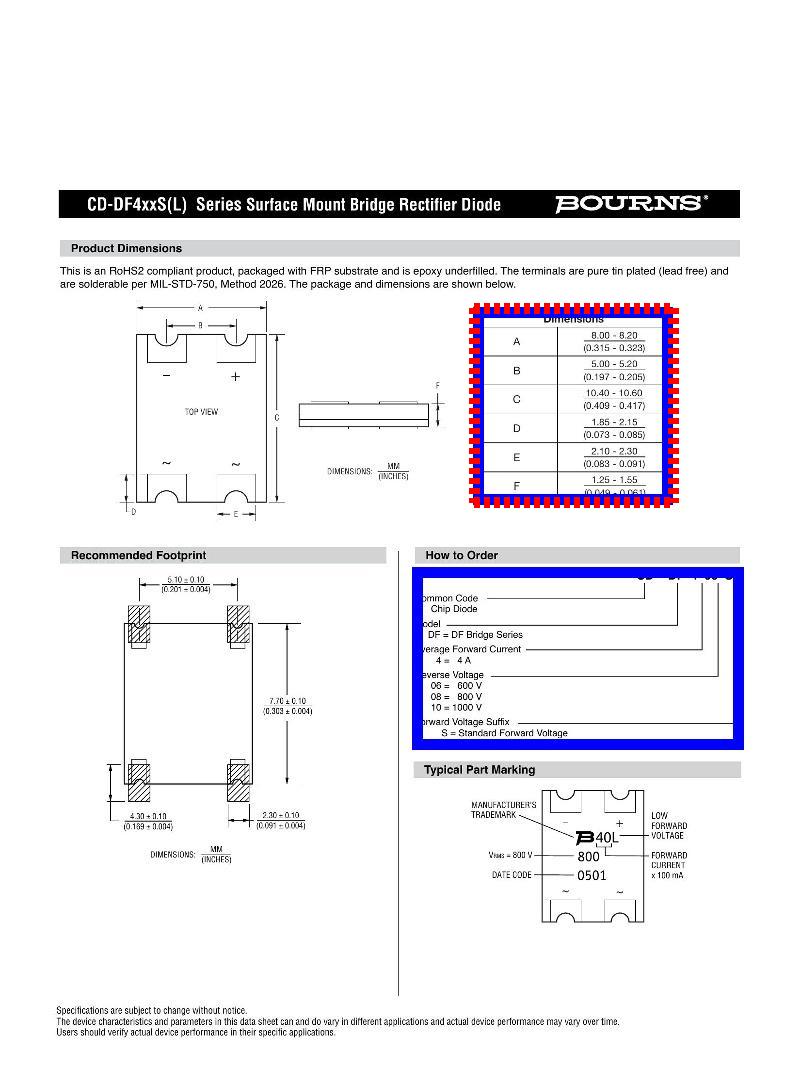}}}
\centerline{\textit{UNLV}\hspace{0.1\textwidth}\textit{ICDAR-2019}\hspace{0.1\textwidth}\textit{ICT-TD}}
\vspace{0.003\textwidth}
\centerline{
\fbox{\includegraphics[width=0.13\textwidth,height=0.14\textwidth]{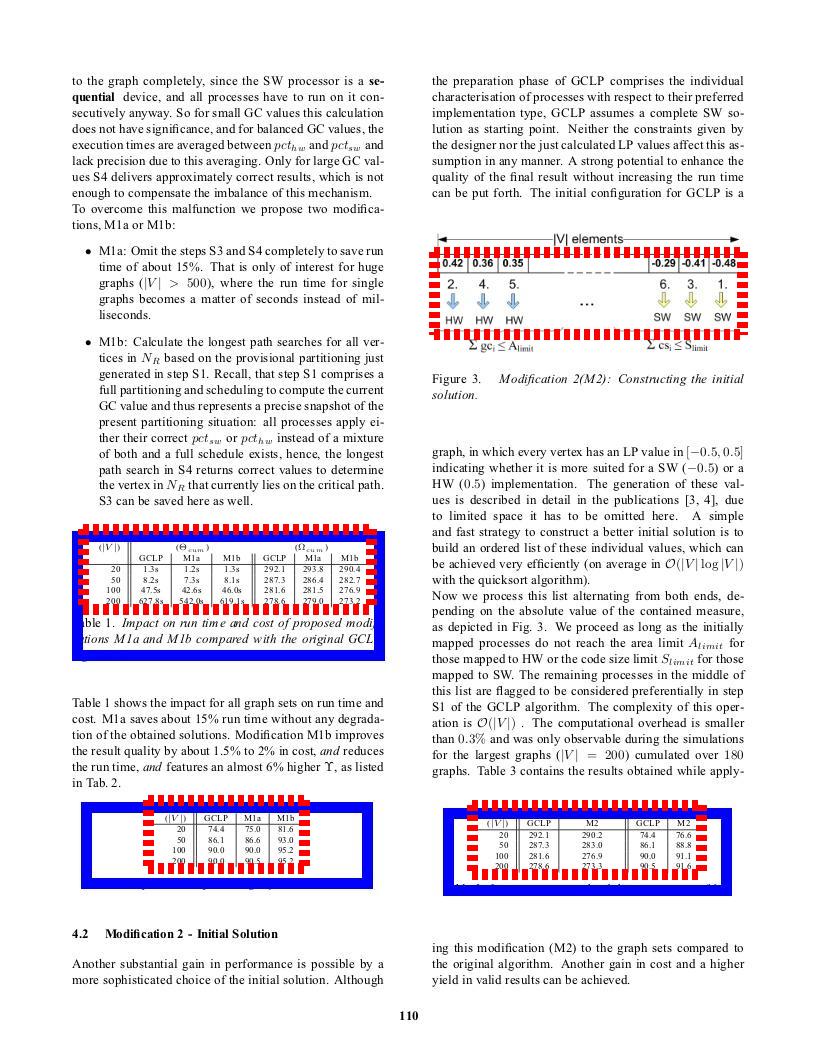}}
\hspace{0.0001\textwidth}
\fbox{\includegraphics[width=0.13\textwidth,height=0.14\textwidth]{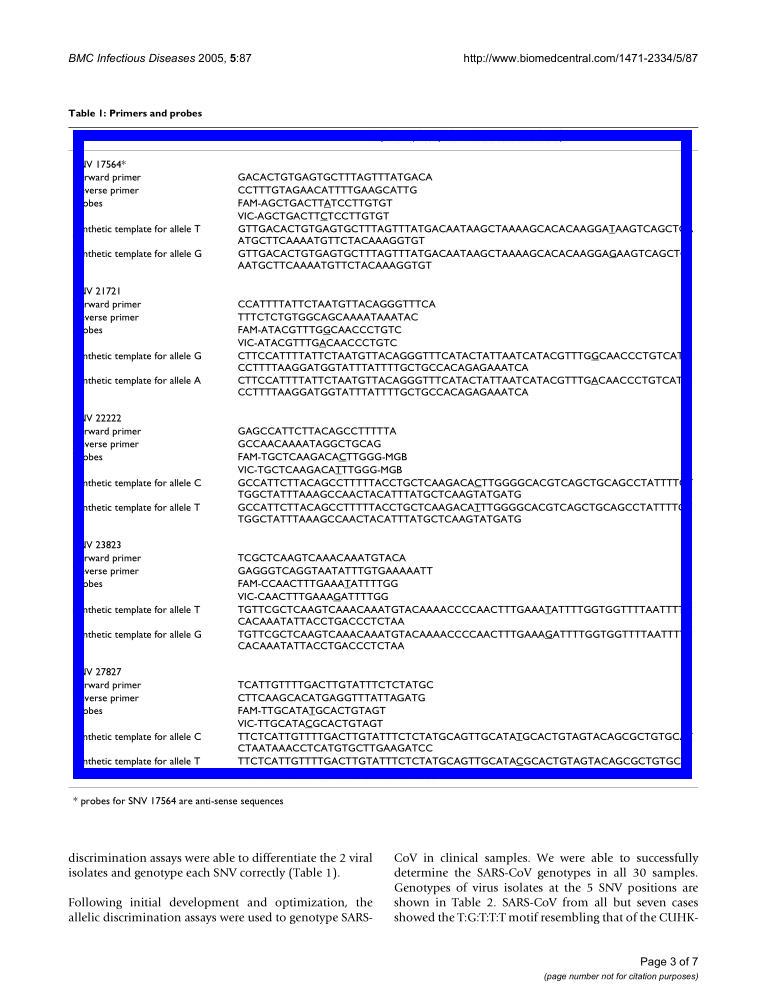}}
\hspace{0.0001\textwidth}
\fbox{\includegraphics[width=0.13\textwidth,height=0.14\textwidth]{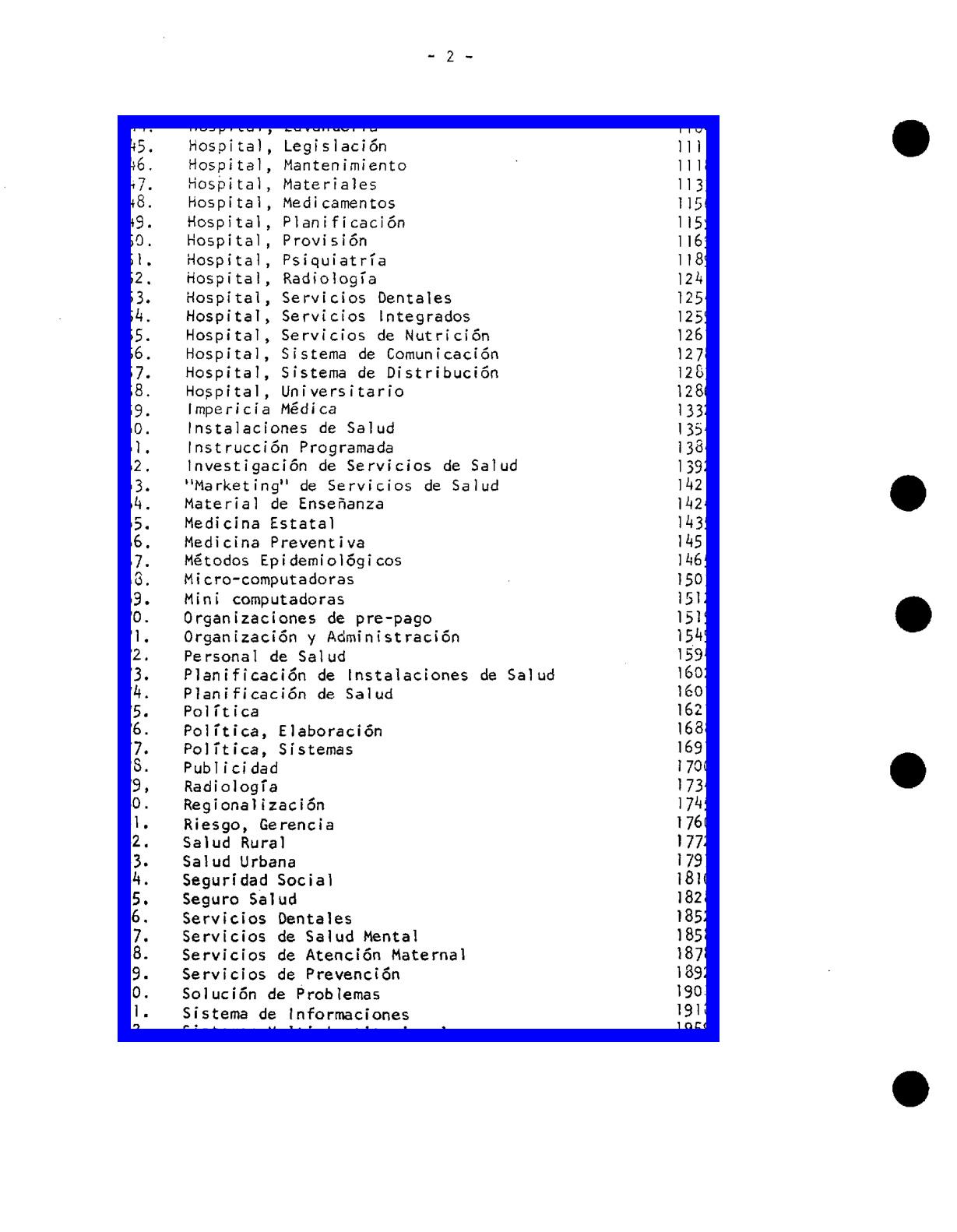}}}
\centerline{\textit{Marmot}\hspace{0.1\textwidth}\textit{PubTables}\hspace{0.1\textwidth} \textit{TNCR}}
\caption{Shows a few failure results on multiple benchmarks using \textbf{UniTabDet}. The red dotted box represents the detected tables by \textbf{UniTabDet}, while the blue boxes indicate corresponding ground truths.}\label{fig:failure_result}
\vspace{-0.03\textwidth}
\end{figure}

Although \textbf{UniTabDet} trained on \textbf{UniTabBank} demonstrates strong performance across multiple benchmarks, Fig.~\ref{fig:failure_result} presents several representative failure cases that reveal its current limitations. In datasets like \textit{UNLV}, \textit{PubTables}, and \textit{TNCR}, errors frequently occur when tables lack clear row and column separators or well-defined headers, making it challenging for the model to infer the structure accurately. Similarly, in \textit{ICDAR-2019}, the model struggles with archival documents, where degraded scan quality, faded ink, or full-page spanning tables reduce detection accuracy. The \textit{ICT-TD} dataset poses additional challenges due to its unconventional or highly complex table layouts, which often deviate from standard structures and cause boundary localization errors. These examples highlight that while \textbf{UniTabDet} achieves robust overall performance, it remains sensitive to ambiguous, noisy, or irregular table formats. Addressing these limitations is important for improving the model’s robustness and generalization in future work.

\subsection{Ablation Study}
\paragraph{Choice of Architecture:}

We selected \textbf{YOLOv11} (\textbf{UniTabDet}) as a baseline because it provides an efficient, scalable, and robust baseline for table detection while ensuring fast inference and easy deployment. Our aim is to highlight the value of \textbf{UniTabBank} rather than propose a novel architecture. As shown in Table~\ref{tab:architecture_choice}, \textbf{UniTabDet} achieves the highest accuracy (AP = 0.959), outperforming both DocLayOut built on YOLOv10~\cite{wang2024yolov10} (AP = 0.956) and TATR (AP = 0.723). This demonstrates that \textbf{UniTabDet} offers the best balance of accuracy, robustness, and practical usability.

\begin{table}[!ht]
\centering
\small
\addtolength{\tabcolsep}{-2.0pt}
\begin{tabular}{l|c|c|c} \hline
\textbf{Model} &\textbf{AP\textsubscript{50}} &\textbf{AP\textsubscript{75}} &\textbf{AP} \\ \hline
DocLayOut~\cite{zhao2024doclayout} &\textbf{0.984} &\textbf{0.972} &\underline{0.956} \\
TATR~\cite{pubtables_dataset}  &0.895 &0.780 &0.723  \\
SparseTableDet~\cite{xiao2023table} &0.927 &0.899 &0.874 \\
\textbf{UniTabDet}  &\underline{0.981} &\underline{0.971} &\textbf{0.959}  \\\hline
\end{tabular}
\caption{Comparison of \textbf{UniTabDet} with DocLayOut, TATR, and SparseTableDet on \textbf{UniTabBank}. Results show that \textbf{UniTabDet} achieves the highest accuracy (AP), justifying its choice as the backbone for our benchmark. Bold and underlined values represent the best and second-best results, respectively.}\label{tab:architecture_choice}
\vspace{-0.03\textwidth}
\end{table}

\paragraph{Model Parameters:} Table~\ref{tab:result_parameter} presents the relationship between model size and performance. The largest \textbf{UniTabDet} model, with 56.9M parameters, achieves the highest AP of 0.959. However, a significantly smaller model with only 2.6M parameters shows just a minor drop of 0.4\% in AP. This indicates that lightweight models can deliver competitive performance while being more suitable for deployment in real-world applications with limited computational resources.   

\begin{table}[!ht]
\centering
\small
\addtolength{\tabcolsep}{-2.0pt}
\begin{tabular}{l r|r r r } \hline
\textbf{Model} &\textbf{\#Params (M)} &\multicolumn{3}{c}{\textbf{Test: UniTabBank}} \\\cline{3-5}
& &\textbf{AP\textsubscript{50}} &\textbf{AP\textsubscript{75}} &\textbf{AP}  \\\hline
UniTabDet ($n$) &2.6 &\underline{0.984} &\underline{0.972} &\underline{0.955} \\
UniTabDet ($s$) &9.4 &0.982 &0.971 &0.953  \\
UniTabDet ($m$) &20.1 &0.981 &0.970 &0.954  \\
UniTabDet ($l$) &25.3 &\textbf{0.985} &\textbf{0.973} &\underline{0.955}  \\
UniTabDet ($x$) &56.9 &0.981 &0.971 &\textbf{0.959} \\\hline
\end{tabular}
\caption{Performance comparison on the UniTabBank dataset using different UniTabDet model variants. Here, $n$, $s$, $m$, $l$, and $x$ represent the tiny, small, medium, large, and extra-large configurations, respectively.}\label{tab:result_parameter}
\vspace{-0.03\textwidth}
\end{table}

\paragraph{Impact of IoU:} Table~\ref{tab:cross_dataset} presents the performance of \textbf{UniTabDet} trained with \textbf{UniTabBank}, across multiple benchmarks at different IoU thresholds. The results show that the Average Precision (AP) at IoU 0.75 and the mean AP over IoU [0.5–0.95] are closely aligned with the AP at IoU 0.5 (\textbf{UniTabBank}, \textit{TableBank}, \textit{PubTables}, \textit{STDW}). This consistency across thresholds indicates the robustness and reliability of the model in accurately detecting tables under varying evaluation criteria.

\begin{figure}[!ht]
\centerline{
\fbox{\includegraphics[width=0.14\textwidth,height=0.15\textwidth]{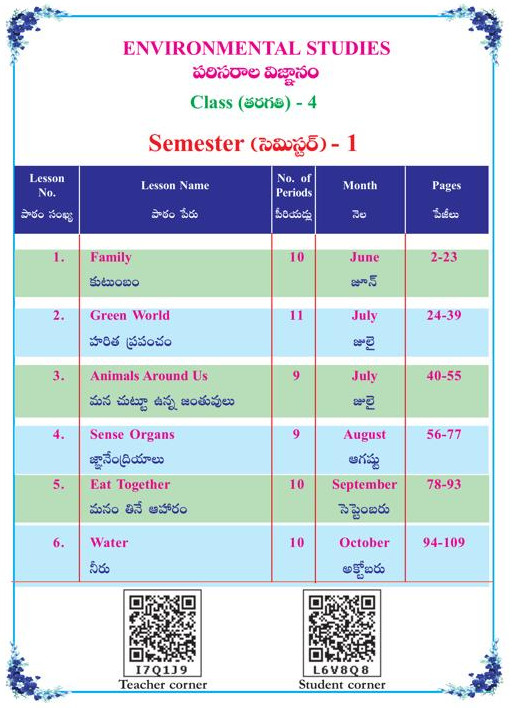}}
\hspace{-0.0005\textwidth}
\fbox{\includegraphics[width=0.14\textwidth,height=0.15\textwidth]{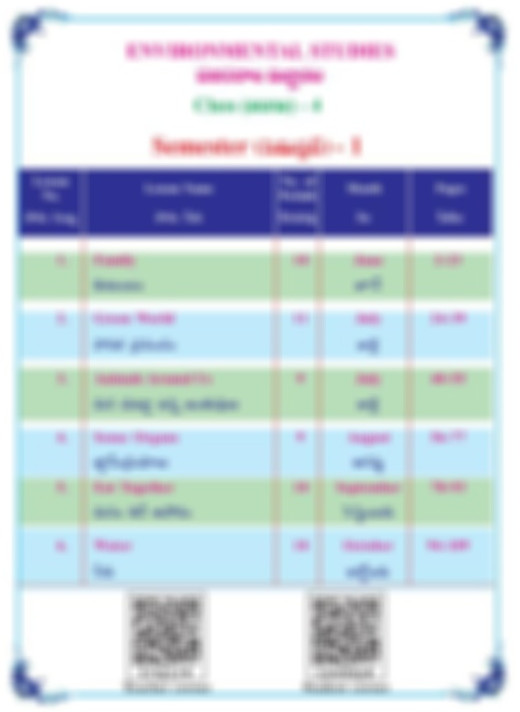}}
\hspace{-0.0005\textwidth}
\fbox{\includegraphics[width=0.14\textwidth,height=0.15\textwidth]{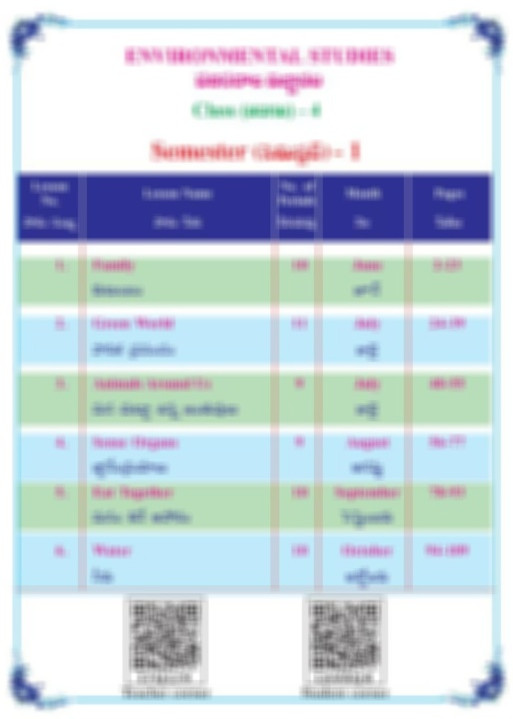}}}
\centerline{(a)\hspace{0.12\textwidth} (b)\hspace{0.12\textwidth} (c)} 
\caption{Example of (a) a training image and its corresponding blurred versions (with content in a mixture of English and Telugu languages) using (b) Gaussian blur and (c) average blur techniques. Better view in Zoom.}\label{fig:blur_version}
\vspace{-0.01\textwidth}
\end{figure}

\paragraph{Importance of Language:} To assess the influence of language or script on table detection, we apply three different blurring techniques to the training images --- Gaussian blur (0,5), Median blur (7$\times$7), and Average blur (9$\times$9) --- to suppress textual details while preserving structural layout. Examples of the original and blurred images are shown in Fig.~\ref{fig:blur_version}. Using these modified training sets, we train three models: \textbf{UniTabDet}$^{\alpha}$, \textbf{UniTabDet}$^{\beta}$, and \textbf{UniTabDet}$^{\gamma}$, corresponding to the respective blur types. Table~\ref{tab:result_script} shows performance drops of 0.8\%, 3.7\%, and 2.2\% (AP at IoU [0.5-0.95]) for \textbf{UniTabDet}$^{\alpha}$, \textbf{UniTabDet}$^{\beta}$, and \textbf{UniTabDet}$^{\gamma}$, respectively, compared to the original \textbf{UniTabDet}, indicating that table detection depends little on the script or language of the table content.

\begin{table}[!ht]
\centering
\small
\addtolength{\tabcolsep}{-1.5pt}
\begin{tabular}{l l|r r r } \hline
\textbf{Model} &\textbf{Blur} &\multicolumn{3}{|c}{\textbf{Test: UniTabBank}} \\\cline{3-5}
 & &\textbf{AP\textsubscript{50}} &\textbf{AP\textsubscript{75}} &\textbf{AP}  \\\hline
\textbf{UniTabDet}$^{\alpha}$ &Gaussian &\textbf{0.985} &\textbf{0.972} &\underline{0.951} \\
\textbf{UniTabDet}$^{\beta}$ &Median   &0.972 &0.954 &0.922 \\
\textbf{UniTabDet}$^{\gamma}$ &Average  &\underline{0.983} &0.965 &0.937 \\
\textbf{UniTabDet} &-        &0.981 &\underline{0.971} &\textbf{0.959} \\\hline
\end{tabular}
\caption{Performance comparison between the original \textbf{UniTabDet} and its blurred variants to evaluate the impact of table content language on detection accuracy. }\label{tab:result_script}
\end{table}

\section{Conclusion}

This paper presents \textbf{UniTabBank}, a large-scale table detection dataset comprising four document types collected through PDF rendering, scanning, and photographing. Designed to reflect real-world scenarios, \textbf{UniTabBank} offers diverse formats, languages, layouts, and acquisition conditions, making it a strong benchmark for robust table detection. We introduce \textbf{UniTabDet}, a YOLO-based table detection model, and evaluate it on nine widely used table detection benchmarks. Across all benchmarks, \textbf{UniTabDet} consistently outperforms existing state-of-the-art methods. We train the model on both individual benchmark datasets and on \textbf{UniTabBank}, then test it across multiple benchmarks. Models trained on \textbf{UniTabBank} achieve consistently strong results across diverse datasets, demonstrating superior cross-dataset generalization compared to existing benchmarks.

\section*{Acknowledgment}
This work is supported by MeitY, Government of India, through
the NLTM-Bhashini project.

{
\small
\bibliographystyle{ieeenat_fullname}
\bibliography{main}

@String(PAMI = {IEEE Trans. Pattern Anal. Mach. Intell.})

@String(IJCV = {Int. J. Comput. Vis.})

@String(CVPR= {IEEE Conf. Comput. Vis. Pattern Recog.})

@String(ICCV= {Int. Conf. Comput. Vis.})

@String(ECCV= {Eur. Conf. Comput. Vis.})

@String(ICPR = {Int. Conf. Pattern Recog.})

@String(AAAI = {AAAI})

@String(CVPRW= {IEEE Conf. Comput. Vis. Pattern Recog. Worksh.})

@String(PAMI  = {IEEE TPAMI})

@String(IJCV  = {IJCV})

@String(CVPR  = {CVPR})

@String(ICCV  = {ICCV})

@String(ECCV  = {ECCV})

@String(ICPR  = {ICPR})

@String(CVPRW= {CVPRW})

@inproceedings{icdar2013_dataset,
title={ICDAR 2013 table competition},
author={G{\"o}bel, Max and Hassan, Tamir and Oro, Ermelinda and Orsi, Giorgio},
booktitle={ICDAR},
pages={1449--1453},
year={2013}
}

@inproceedings{tablebank_dataset,
title={Table{B}ank: Table benchmark for image-based table detection and recognition},
author={Li, Minghao and Cui, Lei and Huang, Shaohan and Wei, Furu and Zhou, Ming and Li, Zhoujun},
booktitle={COLING},
pages={1918--1925},
year={2020}
}

@article{tncr_dataset,
title={T{NCR}: Table net detection and classification dataset},
author={Abdallah, Abdelrahman and Berendeyev, Alexander and Nuradin, Islam and Nurseitov, Daniyar},
journal={Neurocomputing},
volume={473},
pages={79--97},
year={2022}
}

@inproceedings{icdar2019_dataset,
title={ICDAR 2019 competition on table detection and recognition (cTDaR)},
author={Gao, Liangcai and Huang, Yilun and D{\'e}jean, Herv{\'e} and Meunier, Jean-Luc and Yan, Qinqin and Fang, Yu and Kleber, Florian and Lang, Eva},
booktitle={ICDAR},
pages={1510--1515},
year={2019}
}

@inproceedings{unlv_dataset,
title={Table detection in heterogeneous documents},
author={Shafait, Faisal and Smith, Ray},
booktitle={DAS},
pages={65--72},
year={2010}
}

@inproceedings{deepfigures_dataset,
author = {Siegel, Noah and Lourie, Nicholas and Power, Russell and Ammar, Waleed},
title = {Extracting Scientific Figures with Distantly Supervised Neural Networks},
booktitle = {ACM/IEEE  JCDL},
pages = {223–-232},
year = {2018}
}

@inproceedings{marmot_dataset,
title={Dataset, ground-truth and performance metrics for table detection evaluation},
author={Fang, Jing and Tao, Xin and Tang, Zhi and Qiu, Ruiheng and Liu, Ying},
booktitle={DAS},
pages={445--449},
year={2012}
}

@article{cte_dataset,
title={CTE: A dataset for contextualized table extraction},
author={Gemelli, Andrea and Vivoli, Emanuele and Marinai, Simone},
journal={arXiv preprint arXiv:2302.01451},
year={2023}
}

@inproceedings{pubtables_dataset,
title={PubTables-1M: Towards comprehensive table extraction from unstructured documents},
author={Smock, B and Pesala, R and Abraham, R},
booktitle={CVPR},
pages={4624--4632},
year={2021}
}

@article{stdw_dataset,
title={Table Detection in the Wild: A Novel Diverse Table Detection Dataset and Method},
author={Haloi, Mrinal and Shekhar, Shashank and Fande, Nikhil and Dash, Siddhant Swaroop and others},
journal={arXiv preprint arXiv:2209.09207},
year={2022}
}

@article{camcap_dataset,
title={Junction-based table detection in camera-captured document images},
author={Seo, Wonkyo and Koo, Hyung Il and Cho, Nam Ik},
journal={IJDAR},
volume={18},
pages={47--57},
year={2015}
}

@inproceedings{publaynet_dataset,
title={Publaynet: largest dataset ever for document layout analysis},
author={Zhong, Xu and Tang, Jianbin and Yepes, Antonio Jimeno},
booktitle={ICDAR},
pages={1015--1022},
year={2019}
}

@misc{pyreddy1997tinti,
title={Tinti: A system for retrieval in text tables title2},
author={Pyreddy, P and Croft, WB},
year={1997},
publisher={University of Massachusetts}
}

@article{seo2015junction,
title={Junction-based table detection in camera-captured document images},
author={Seo, Wonkyo and Koo, Hyung Il and Cho, Nam Ik},
journal={IJDAR},
volume={18},
pages={47--57},
year={2015}
}

@inproceedings{kasar2013learning,
title={Learning to detect tables in scanned document images using line information},
author={Kasar, Thotreingam and Barlas, Philippine and Adam, Sebastien and Chatelain, Cl{\'e}ment and Paquet, Thierry},
booktitle={ICDAR},
pages={1185--1189},
year={2013}
}

@inproceedings{itonori1993table,
title={Table structure recognition based on textblock arrangement and ruled line position},
author={Itonori, Katsuhiko},
booktitle={ICDAR},
pages={765--768},
year={1993}
}

@inproceedings{chandran1993structural,
title={Structural recognition of tabulated data},
author={Chandran, Surekha and Kasturi, Rangachar},
booktitle={ICDAR},
pages={516--519},
year={1993}
}

@article{tupaj1996extracting,
title={Extracting tabular information from text files},
author={Tupaj, Scott and Shi, Zhongwen and Chang, C Hwa and Alam, Hassan},
journal={EECS Department, Tufts University, Medford, USA},
volume={1},
year={1996}
}

@inproceedings{hirayama1995method,
title={A method for table structure analysis using DP matching},
author={Hirayama, Yuki},
booktitle={ICDAR},
volume={2},
pages={583--586},
year={1995}
}

@inproceedings{gatos2005automatic,
title={Automatic table detection in document images},
author={Gatos, Basilios and Danatsas, Dimitrios and Pratikakis, Ioannis and Perantonis, Stavros J},
booktitle={ICAPR},
pages={609--618},
year={2005}
}

@inproceedings{hu1999medium,
title={Medium-independent table detection},
author={Hu, Jianying and Kashi, Ramanujan S and Lopresti, Daniel P and Wilfong, Gordon},
booktitle={DRR},
pages={291--302},
year={1999}
}

@article{pedro2013using,
title={Using grammars for pattern recognition in images: a systematic review},
author={Pedro, Ricardo Wandr{\'e} Dias and Nunes, F{\'a}tima LS and Machado-Lima, Ariane},
journal={ACM CSUR},
volume={46},
number={2},
pages={1--34},
year={2013}
}

@inproceedings{hao2016table,
title={A table detection method for pdf documents based on convolutional neural networks},
author={Hao, Leipeng and Gao, Liangcai and Yi, Xiaohan and Tang, Zhi},
booktitle={DAS},
pages={287--292},
year={2016}
}

@inproceedings{gilani2017table,
title={Table detection using deep learning},
author={Gilani, Azka and Qasim, Shah Rukh and Malik, Imran and Shafait, Faisal},
booktitle={ICDAR},
pages={771--776},
year={2017}
}

@article{ren2015faster,
title={Faster {R-CNN}: Towards real-time object detection with region proposal networks},
author={Ren, Shaoqing and He, Kaiming and Girshick, Ross and Sun, Jian},
journal={NeurIPs},
volume={28},
year={2015}
}

@inproceedings{sun2019faster,
title={Faster R-CNN based table detection combining corner locating},
author={Sun, Ningning and Zhu, Yuanping and Hu, Xiaoming},
booktitle={ICDAR},
pages={1314--1319},
year={2019}
}

@inproceedings{casado2020benefits,
title={The benefits of close-domain fine-tuning for table detection in document images},
author={Casado-Garc{\'\i}a, {\'A}ngela and Dom{\'\i}nguez, C{\'e}sar and Heras, J{\'o}nathan and Mata, Eloy and Pascual, Vico},
booktitle={DAS},
pages={199--215},
year={2020}
}

@inproceedings{he2017mask,
title={Mask {R-CNN}},
author={He, Kaiming and Gkioxari, Georgia and Doll{\'a}r, Piotr and Girshick, Ross},
booktitle={ICCV},
pages={2961--2969},
year={2017}
}

@inproceedings{lin2017focal,
title={Focal loss for dense object detection},
author={Lin, Tsung-Yi and Goyal, Priya and Girshick, Ross and He, Kaiming and Doll{\'a}r, Piotr},
booktitle={ICCV},
pages={2980--2988},
year={2017}
}

@inproceedings{liu2016ssd,
title={{SSD}: Single shot multibox detector},
author={Liu, Wei and Anguelov, Dragomir and Erhan, Dumitru and Szegedy, Christian and Reed, Scott and Fu, Cheng-Yang and Berg, Alexander C},
booktitle={ECCV},
pages={21--37},
year={2016}
}

@inproceedings{redmon2016you,
title={You only look once: Unified, real-time object detection},
author={Redmon, Joseph and Divvala, Santosh and Girshick, Ross and Farhadi, Ali},
booktitle={CVPR},
pages={779--788},
year={2016}
}

@inproceedings{agarwal2021cdec,
title={{CD}e{C-N}et: Composite deformable cascade network for table detection in document images},
author={Agarwal, Madhav and Mondal, Ajoy and Jawahar, CV},
booktitle={ICPR},
pages={9491--9498},
year={2021}
}

@inproceedings{cai2018cascade,
title={Cascade {R-CNN}: Delving into high quality object detection},
author={Cai, Zhaowei and Vasconcelos, Nuno},
booktitle={CVPR},
pages={6154--6162},
year={2018}
}

@inproceedings{prasad2020cascadetabnet,
title={Cascade{T}ab{N}et: An approach for end to end table detection and structure recognition from image-based documents},
author={Prasad, Devashish and Gadpal, Ayan and Kapadni, Kshitij and Visave, Manish and Sultanpure, Kavita},
booktitle={CVPRW},
pages={572--573},
year={2020}
}

@article{wang2020deep,
title={Deep high-resolution representation learning for visual recognition},
author={Wang, Jingdong and Sun, Ke and Cheng, Tianheng and Jiang, Borui and Deng, Chaorui and Zhao, Yang and Liu, Dong and Mu, Yadong and Tan, Mingkui and Wang, Xinggang and others},
journal={IEEE trans. on PAMI},
volume={43},
number={10},
pages={3349--3364},
year={2020}
}

@inproceedings{paliwal2019tablenet,
title={Table{N}et: Deep learning model for end-to-end table detection and tabular data extraction from scanned document images},
author={Paliwal, Shubham Singh and Vishwanath, D and Rahul, Rohit and Sharma, Monika and Vig, Lovekesh},
booktitle={ICDAR},
pages={128--133},
year={2019}
}

@inproceedings{long2015fully,
title={Fully convolutional networks for semantic segmentation},
author={Long, Jonathan and Shelhamer, Evan and Darrell, Trevor},
booktitle={CVPR},
pages={3431--3440},
year={2015}
}

@inproceedings{dong2019tablesense,
title={Table{S}ense: Spreadsheet table detection with convolutional neural networks},
author={Dong, Haoyu and Liu, Shijie and Han, Shi and Fu, Zhouyu and Zhang, Dongmei},
booktitle={AAAI},
pages={69--76},
year={2019}
}

@inproceedings{fischer2021multi,
title={Multi-type-td-tsr--extracting tables from document images using a multi-stage pipeline for table detection and table structure recognition: From ocr to structured table representations},
author={Fischer, Pascal and Smajic, Alen and Abrami, Giuseppe and Mehler, Alexander},
booktitle={KI},
pages={95--108},
year={2021}
}

@inproceedings{huang2019yolo,
title={A YOLO-based table detection method},
author={Huang, Yilun and Yan, Qinqin and Li, Yibo and Chen, Yifan and Wang, Xiong and Gao, Liangcai and Tang, Zhi},
booktitle={ICDAR},
pages={813--818},
year={2019}
}

@article{redmon2018yolov3,
title={Yolov3: An incremental improvement},
author={Redmon, Joseph and Farhadi, Ali},
journal={arXiv preprint arXiv:1804.02767},
year={2018}
}

@inproceedings{carion2020end,
title={End-to-end object detection with transformers},
author={Carion, Nicolas and Massa, Francisco and Synnaeve, Gabriel and Usunier, Nicolas and Kirillov, Alexander and Zagoruyko, Sergey},
booktitle={ECCV},
pages={213--229},
year={2020}
}

@article{zhu2020deformable,
title={Deformable {DETR}: Deformable transformers for end-to-end object detection},
author={Zhu, Xizhou and Su, Weijie and Lu, Lewei and Li, Bin and Wang, Xiaogang and Dai, Jifeng},
journal={arXiv preprint arXiv:2010.04159},
year={2020}
}

@article{xiao2023table,
title={Table detection for visually rich document images},
author={Xiao, Bin and Simsek, Murat and Kantarci, Burak and Alkheir, Ala Abu},
journal={Knowledge-Based Systems},
volume={282},
pages={111080--111115},
year={2023},
publisher={Elsevier}
}

@inproceedings{sun2021sparse,
title={Sparse {R-CNN}: End-to-end object detection with learnable proposals},
author={Sun, Peize and Zhang, Rufeng and Jiang, Yi and Kong, Tao and Xu, Chenfeng and Zhan, Wei and Tomizuka, Masayoshi and Li, Lei and Yuan, Zehuan and Wang, Changhu and others},
booktitle={CVPR},
pages={14454--14463},
year={2021}
}

@article{kasem2024deep,
title={Deep Learning for Table Detection and Structure Recognition: A Survey},
author={Kasem, Mahmoud salaheldin and Abdallah, Abdelrahman and Berendeyev, Alexander and Elkady, Ebrahem and Mahmoud, Mohamed and Abdalla, Mahmoud and Hamada, Mohamed and Vascon, Sebastiano and Nurseitov, Daniyar and Taj-eddin, Islam},
journal={ACM Computing Surveys},
volume={56},
number={12},
year={2024}
}

@article{trivedi2024tabsniper,
title={Tab{S}niper: Towards Accurate Table Detection \& Structure Recognition for Bank Statements},
author={Trivedi, Abhishek and Mukherjee, Sourajit and Singh, Rajat Kumar and Agarwal, Vani and Ramakrishnan, Sriranjani and Bhatt, Himanshu S},
journal={arXiv preprint arXiv:2412.12827},
year={2024}
}

@inproceedings{polewczyk2024clustertabnet,
title={Cluster{T}ab{N}et: Supervised clustering method for table detection and table structure recognition},
author={Polewczyk, Marek and Spinaci, Marco},
booktitle={ICDAR},
pages={334--349},
year={2024}
}

@article{wang2025transtab,
title={Trans{T}ab: A transformer-based approach for table detection and tabular data extraction from scanned document images},
author={Wang, Yongzhou and Lv, Wenliang and Wu, Weijie and Xie, Guanheng and Lu, BiBo and Wang, ChunYang and Zhan, Chao and Su, Baishun},
journal={Machine Learning with Applications},
pages={100665--100678},
year={2025}
}

@article{xiao2025revisiting,
title={Revisiting table detection datasets for visually rich documents},
author={Xiao, Bin and Simsek, Murat and Kantarci, Burak and Alkheir, Ala Abu},
journal={IJDAR},
pages={1--20},
year={2025}
}

@article{fernandes2022tabledet,
title={Table{D}et: An end-to-end deep learning approach for table detection and table image classification in data sheet images},
author={Fernandes, Johan and Simsek, Murat and Kantarci, Burak and Khan, Shahzad},
journal={Neurocomputing},
volume={468},
pages={317--334},
year={2022}
}

@article{zhao2024doclayout,
title={Doclayout-yolo: Enhancing document layout analysis through diverse synthetic data and global-to-local adaptive perception},
author={Zhao, Zhiyuan and Kang, Hengrui and Wang, Bin and He, Conghui},
journal={arXiv preprint arXiv:2410.12628},
year={2024}
}

@article{dosovitskiy2020image,
title={An image is worth 16x16 words: Transformers for image recognition at scale},
author={Dosovitskiy, Alexey and Beyer, Lucas and Kolesnikov, Alexander and Weissenborn, Dirk and Zhai, Xiaohua and Unterthiner, Thomas and Dehghani, Mostafa and Minderer, Matthias and Heigold, Georg and Gelly, Sylvain and others},
journal={arXiv preprint arXiv:2010.11929},
year={2020}
}

@article{khanam2024yolov11,
title={Yolov11: An overview of the key architectural enhancements},
author={Khanam, Rahima and Hussain, Muhammad},
journal={arXiv preprint arXiv:2410.17725},
year={2024}
}

@inproceedings{jirachanchaisiri2025trh2tqa,
title={TRH2TQA: Table Recognition with Hierarchical Relationships to Table Question-Answering on Business Table Images},
author={Jirachanchaisiri, Pongsakorn and Ly, Nam Tuan and Takasu, Atsuhiro},
booktitle={WACV},
pages={8844--8852},
year={2025}
}

@inproceedings{raja2025treading,
title={Treading Towards Privacy-Preserving Table Structure Recognition},
author={Raja, Sachin and Mandal, Ajoy and Jawahar, CV},
booktitle={WACV},
pages={2311--2321},
year={2025}
}

@inproceedings{raja2022visual,
title={Visual understanding of complex table structures from document images},
author={Raja, Sachin and Mondal, Ajoy and Jawahar, CV},
booktitle={WACV},
pages={2299--2308},
year={2022}
}

@inproceedings{tschirschwitz2025cisol,
title={CISOL: An Open and Extensible Dataset for Table Structure Recognition in the Construction Industry},
author={Tschirschwitz, David and Rodehorst, Volker},
booktitle={WACV},
pages={7605--7613},
year={2025}
}

@article{everingham2010pascal,
title={The pascal visual object classes (voc) challenge},
author={Everingham, Mark and Van Gool, Luc and Williams, Christopher KI and Winn, John and Zisserman, Andrew},
journal={IJCV},
volume={88},
number={2},
pages={303--338},
year={2010}
}

@inproceedings{wang2024yolov10,
title={Yolov10: Real-time end-to-end object detection},
author={Wang, Ao and Chen, Hui and Liu, Lihao and Chen, Kai and Lin, Zijia and Han, Jungong and others},
booktitle={NeurIPS},
pages={107984--108011},
year={2024}
}
}

\end{document}